\pdfoutput=1
\PassOptionsToPackage{table}{xcolor}
\documentclass{bmvc2k}

\usepackage{amsmath,amssymb}
\usepackage{booktabs}
\usepackage{multirow}
\usepackage{makecell}
\usepackage{rotating}
\usepackage{algorithm}
\usepackage{algorithmic}
\hypersetup{linkcolor=blue} %
\def\eg{\emph{e.g}\bmvaOneDot}

\def\etal{\emph{et al}\bmvaOneDot}

\title{Enhancing Transferability of Targeted Adversarial Attacks\\ for Object Detection}

\addauthor{Alexis Winter}{alexis.winter@cea.fr}{1}
\addauthor{Romaric Audigier}{romaric.audigier@cea.fr}{1}
\addauthor{Angelique Loesch}{angelique.loesch@cea.fr}{1}
\addauthor{Bertrand Luvison}{bertrand.luvison@cea.fr}{1}
\addinstitution{
 Universit\'e Paris-Saclay, CEA, List\\
 F-91191, Palaiseau, France
}

\runninghead{Winter et al.}{Transferable Targeted Attacks for Object Detection}

\begin{document}

\maketitle

\begin{abstract}
Safety-critical object detection systems based on deep neural networks can be compromised by adversarial examples, which are inputs altered by small, bounded perturbations. Beyond affecting a single model, these perturbations can also transfer from a source model to deceive unknown detectors. In this work, we focus on targeted misclassification, which allows attackers to introduce specific malicious behaviours into the system. To generate transferable attacks, current methods rely on surrogate ensembling or loss engineering, and still transfer poorly across architectures, \eg, from CNN-based to Transformer-based detectors. In image classification, input transformations used as data augmentations improve the transferability of adversarial examples, but they have rarely been used for targeted attacks on detectors. To bridge these domains, we propose GSOD (Grid Shuffling for Object Detection), a targeted misclassification attack that adapts block-shuffling input transformations from classification to object detection. GSOD randomly shuffles the cells of a fixed uniform grid, with a new permutation for each view, and slices the bounding-box targets along the grid lines so that they move with their cells. Each view breaks the global scene layout while keeping valid, axis-aligned localization targets. This is meant to push the perturbation toward local object features rather than scene context. On PASCAL VOC, GSOD transfers the target class to more unseen detectors than prior targeted attacks. On both PASCAL VOC and MS COCO, it also causes the largest drop in detection performance (mAP and mAR) among the targeted attacks and input transformations we evaluate. Additionally, we provide insights into adapting classification-based transformations and composing ensembles for black-box attacks. Code is available at \url{https://github.com/CEA-LIST/GSOD}.
\end{abstract}

\section{Introduction}
\label{sec:intro}

Deep Neural Networks (DNNs) are known to be vulnerable to \textbf{adversarial examples}, which are inputs modified with small, often imperceptible perturbations that cause the model to make incorrect predictions \cite{goodfellow2014explaining}. While initially studied in white-box settings where the attacker has full access to the model parameters, a more dangerous threat arises from \textbf{adversarial transferability}: the ability of an adversarial example crafted on an accessible surrogate model to successfully deceive a different, unseen target model. This capability is what makes black-box attacks feasible in the real world, as attackers rarely have access to the DNNs deployed in systems such as autonomous driving or surveillance. Consequently, identifying mechanisms for designing robust transfer-based attacks is essential to uncover vulnerabilities in modern perception modules.

While adversarial transferability is well-studied in image classification \cite{chakraborty2021survey,costa2024deep, wang2021admix, wang2023structure, wang2024boosting, guo2025boosting}, generating transferable examples for Object Detection (OD) remains a significantly harder challenge due to the inherent complexity and diversity of detection architectures \cite{ren2015faster, redmon2018yolov3, carion2020end, zhang2023dino}. Unlike classifiers which operate on a purely global perspective, detectors must integrate both local and global features to infer objects at varying scales. While recent advances have significantly improved the transferability of untargeted attacks that indiscriminately degrade performance \cite{wang2020adversarial, ding2024transferable}, \textbf{targeted misclassification attacks} \cite{cai2022context, cai2023ensemble} still struggle to generalize across disparate architectures. We address this gap by focusing on the precise manipulation of object semantics. Whereas untargeted methods indiscriminately degrade detector performance without any control over the final prediction, a successful targeted attack must actively override the source semantics to force a specific, incorrect classification within a localized region. For example, a targeted attack could deceive an autonomous vehicle by forcing it to perceive a stop sign as a high-speed limit sign.

\begin{figure}[t]
    \centering
    \includegraphics[width=\linewidth]{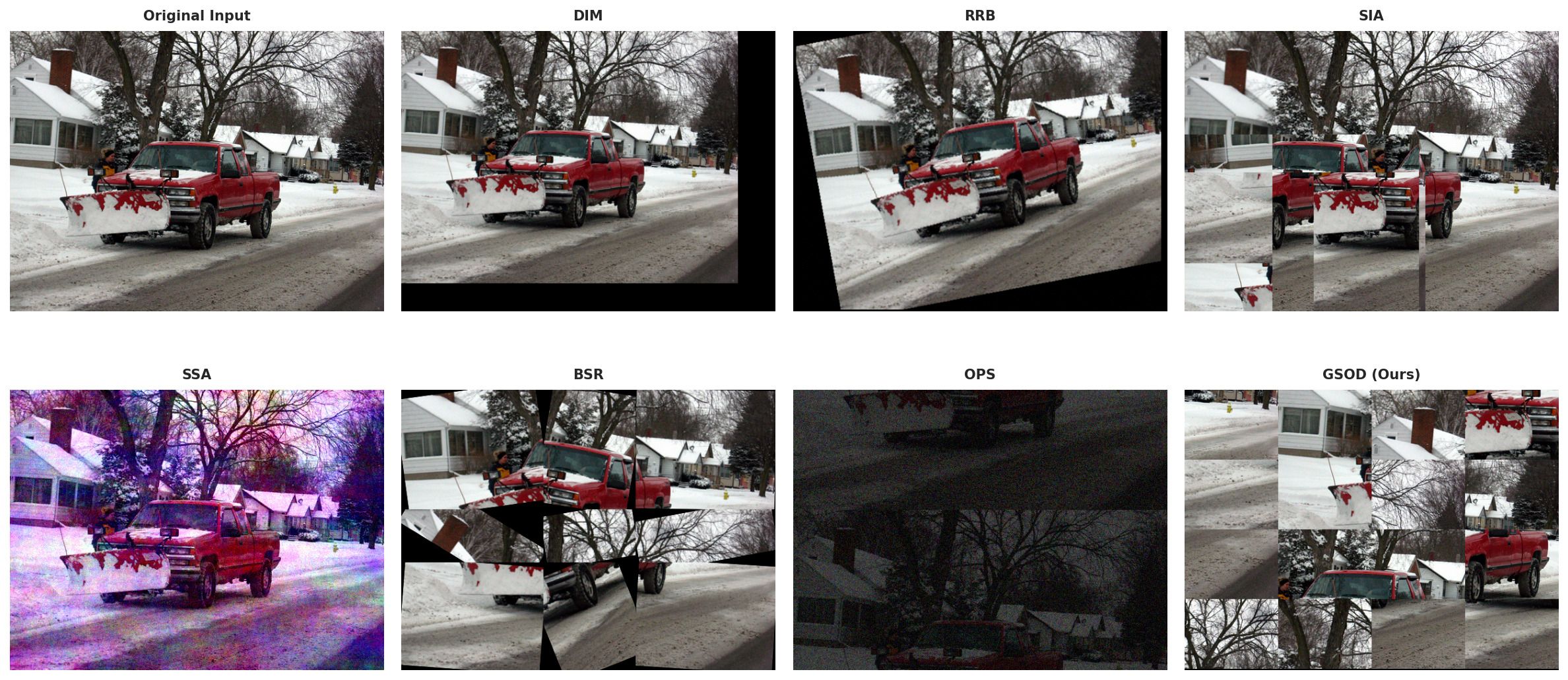}
    \caption{The original input and its transformed images generated by different input transformations for gradient calculation and our proposed GSOD. Unlike prior methods, GSOD preserves the local geometry of the original objects and disrupts global context.}
    \label{fig:all_transforms}
\end{figure}

Input transformations, a standard tool for transferability in classification, have received little adaptation to OD. In image classification, these stochastic augmentations applied during the gradient update steps are standard practice. Their primary goal is to prevent the attack from overfitting to the surrogate model. By optimizing against a distribution of transformed views, the adversary is forced to learn transferable features that generalize better to unseen architectures \cite{xie2019improving, wang2021admix, wang2023structure, wang2024boosting}. However, directly adapting these methods to detection remains suboptimal for two reasons. First, standard geometric transformations often disrupt the precise spatial coherence required for bounding box regression, introducing structural noise into the localization gradients. Second, and more importantly, global transformations or partial block shuffling fail to effectively decouple the object from its environmental context \cite{wang2023structure, wang2024boosting} as illustrated in Fig. \ref{fig:all_transforms}.

Current attempts at transferable targeted misclassification for OD, such as EBAD~\cite{cai2023ensemble} or CAA~\cite{cai2022context}, have largely relied on complex loss engineering or heavy ensemble tuning. However, the transferability of these methods remains limited as they often fail to generalize across significant architectural disparities (\eg, transferring from convolutional neural networks (CNNs) to Transformers) \cite{winter2026benchmarking}. Conversely, methods that focus on feature misalignment for disruption, such as OSFD~\cite{ding2024transferable}, lack the semantic coherence required for targeted attacks. To address these limitations, we propose \textbf{GSOD} (Grid Shuffling for Object Detection), a targeted misclassification attack that adapts the block shuffling of BSR~\cite{wang2024boosting} to the constraints of OD. GSOD changes BSR in three ways: it cuts the image along a uniform grid so that the whole layout can be permuted, it removes rotation so that object boxes stay axis-aligned, and it slices the box targets along the grid so that the detection loss matches each shuffled view. The resulting views break the scene layout, which is meant to push the optimization toward local object features (\eg, texture and shape) shared across OD models rather than background priors.

Our contributions are threefold. First, we propose GSOD, a transferable targeted misclassification attack built on a detection-specific adaptation of block shuffling: uniform-grid permutation without rotation, combined with grid-aligned slicing of the box targets. Second, through extensive experiments across 10 diverse object detectors on PASCAL VOC and MS COCO \cite{everingham2010pascal,lin2014microsoft}, we show that GSOD transfers the target class to more unseen detectors than CAA and EBAD (measured by ASR) and yields the lowest average mAP and mAR over the 10 detectors among all evaluated attacks and transformations. The advantage also holds across object scales, including large objects with stronger structural priors (Appendix~\ref{sec:scale_breakdown}). Finally, beyond the method itself, we provide an empirical insight for transfer-based black-box attacks: we study how the choice of surrogate detectors affects transferability, showing that backbone diversity matters more than head diversity in ensemble construction, and that stable CNN-based heads avoid the high-variance token gradients of Transformer-based heads, which often lead to severe overfitting on surrogate models \cite{zhang2023transferable, ming2024boosting}.

\section{Related Work}
\label{sec:related}

\subsection{Transfer-based Attacks in Image Classification}

\textbf{Gradient and Feature-based Attacks.} Research on enhancing adversarial transferability generally follows two main paradigms: gradient stabilization and feature disruption. The former aims to escape surrogate-specific local optima by smoothing the optimization landscape. Prominent examples include momentum-based methods (MIM~\cite{dong2018boosting}, NIM~\cite{Lin2020Nesterov}) and variance tuning (VIM~\cite{wang2021enhancing}). Parallel to this, feature-based attacks target intrinsic layers presumed to be invariant across architectures. FDA~\cite{ganeshan2019fda} pioneered this by disrupting intermediate features, a strategy refined by subsequent works targeting object-aware features (FIA~\cite{wang2021feature}) and neuron attributions (NAA~\cite{zhang2022improving}).

\textbf{Input Transformations.} Input transformations complement gradient methods and function as stochastic data augmentations applied during the gradient update steps. By optimizing the perturbation against an ensemble of transformed views, these methods force the creation of a more robust attack that survives input variations, effectively approximating an ensemble of models. Early geometric strategies like DIM~\cite{xie2019improving}, TIM~\cite{dong2019evading}, and SIM~\cite{Lin2020Nesterov} enforced scale and translation invariance. Other approaches exploit structural manipulation. Admix~\cite{wang2021admix} mixes portions of other images into the input to calculate gradients, while SSA~\cite{long2022frequency} and SIA~\cite{wang2023structure} operate in the frequency domain and apply diverse transformations to patches, respectively. Recent advances have sought to broaden the transformation space beyond simple geometric operations. STM~\cite{ge2023improving} leverages arbitrary style transfer to augment images across different domains. Similarly, TVIA~\cite{hu2025enhancing} employs a variational autoencoder to explore a latent space of potential transformations. Most recently, OPS~\cite{guo2025boosting} composes the surrogate model with input operators and random perturbations instead of strictly augmenting the data. 

However, directly transferring these classification-oriented techniques to OD introduces critical structural conflicts. Standard global transformations (\eg, DIM, TIM) fail to decouple the object from its environmental context. Even block-based methods like BSR~\cite{wang2024boosting} are structurally limited; as illustrated in Fig.~\ref{fig:all_transforms}, BSR relies on random rectilinear splits which restricts shuffling to preserving row or column alignment. This constraint prevents global rearrangement, leaving significant residual context intact. GSOD keeps BSR's block-shuffling principle and modifies the parts that conflict with detection (Sec.~\ref{sec:gsod_transform}). Furthermore, strategies reliant on cross-category mixing (\eg, Admix) are often inapplicable as detection inputs represent complex scenes with multiple entities and thus lack a clear categorical definition. Similarly, generative approaches (\eg, TVIA, STM) are incompatible because they rely on auxiliary networks trained specifically for classification. Adapting these methods to detection would require a complete redesign and retraining of the generative architecture.

\subsection{Adversarial Attacks on Object Detection}
Attacking detectors is challenging due to architectural diversity (one-stage vs. two-stage, anchor-based vs. anchor-free) and the necessity to integrate both local and global features to infer objects at varying scales. Early white-box methods like DAG \cite{xie2017adversarial}, RAP \cite{li2018robust}, and CAP \cite{zhang2020contextual} specifically exploit the Region Proposal Network (RPN) \cite{ren2015faster}, making them ineffective against one-stage detectors (\eg, YOLO) \cite{redmon2018yolov3} which lack RPNs.

\textbf{Untargeted Attacks.} Untargeted attacks aim to indiscriminately degrade detection performance, and recent methods focus on feature disruption. TOG \cite{chow2020adversarial} disrupts object proposals via iterative gradient attacks on the training loss. UEA \cite{wei2018transferable} combines GAN-based generation with the DAG loss to create visually natural perturbations, while RAD \cite{chen2022relevance} attacks the relevance maps used for model interpretation, exploiting the fact that these feature attributions are often consistent across different architectures. LGP \cite{li2024toward} further improves transferability by adapting local perturbations to object regions. Among these, OSFD \cite{ding2024transferable} is a strong baseline for untargeted transferability. It improves upon previous methods by attacking intermediate features directly, using a customized augmentation strategy, RRB (Resize, Rotation, Blur), to suppress significant object features while amplifying vicinal background noise. Augmentation has also been used elsewhere for untargeted detector attacks: AugTrans~\cite{pandey2026augtrans} applies an object-aware augmentation pipeline, while Ding \etal~\cite{ding2024adversarial} average gradients over randomly combined augmentations together with momentum. HLIF~\cite{ding2025improving} instead perturbs high-level interpretable features. Two further attacks on detectors assume different threat models: NumbOD~\cite{zhou2025numbod} fuses spatial and frequency cues but requires white-box access to the victim, and T-SEA~\cite{huang2023t} optimizes a transferable adversarial patch rather than an image-wide perturbation.

\textbf{Targeted Misclassification.} Targeted attacks require precise feature manipulation rather than general disruption without a specific objective. Current approaches rely heavily on loss engineering. Pick-Object \cite{nezami2021pick} targets specific object instances, while ZQA \cite{cai2022zero} and Targeted Context Attack \cite{sun2024targeted} manipulate the context surrounding the object to mislead predictions. TOG \cite{chow2020adversarial} allows for targeted misclassification but suffers from significant surrogate overfitting. To improve transferability, EBAD \cite{cai2023ensemble} employs an ensemble of surrogates with optimized weighting, while CAA \cite{cai2022context} utilizes context-aware losses to disturb object relationships. However, these methods often fail to transfer effectively across broad architectural gaps (\eg, from CNN-based surrogates to Transformer-based victims like DETR) \cite{winter2026benchmarking} without extensive ensemble tuning. Closer to our setting, RCEN~\cite{ding2024improving} improves targeted transfer with an ensemble framework and a logit loss. Unlike these loss-centric methods, we propose a pure input transformation strategy that forces the optimization of transferable adversarial features while preserving the rectilinear structure necessary for regression integrity.

\section{Methodology}
\label{sec:method}

\subsection{Preliminaries}
We consider a black-box setting where the attacker seeks to generate an adversarial example $x_{adv} = x + \delta$ from a benign image $x$, where $\delta$ denotes the adversarial perturbation. The objective is to deceive a \emph{victim} object detector $f_v(\cdot)$ into predicting a specific target class $y_{\text{target}}$, while satisfying an $\ell_\infty$-norm constraint $\|\delta\|_\infty \leq \epsilon$. The attacker has no access to the victim's architecture, weights or outputs and does not query it: the perturbation is crafted offline on white-box surrogate detectors, and the resulting image is then given to the victim. We focus explicitly on image-specific targeted optimization because universal targeted attacks exhibit low transferability in object detection, making instance-level manipulation essential \cite{winter2026benchmarking}.

Since the victim model parameters are inaccessible, we optimize $\delta$ against a set of \emph{surrogate} detectors $\mathcal{F} = \{f_1, \dots, f_m\}$. Standard object detectors $f$ minimize a composite training loss $\mathcal{L}_{det}(f(x), Y)$  comprising classification, localization, and objectness loss terms:
\begin{equation}
\mathcal{L}_{det}(f(x), Y) = \mathcal{L}_{cls}(c, c^*) + \lambda_{loc}\mathcal{L}_{loc}(b, b^*) + \lambda_{obj}\mathcal{L}_{obj}(o, o^*) ,
\end{equation}
where $f(x) = \{c, b, o\}$ are the predicted class, box, and objectness, and $Y = \{c^*, b^*, o^*\}$ are the ground-truth targets and $\lambda_{i}$ non-negative weights.

To induce targeted misclassification, we construct a \textbf{pseudo-target label set} $\hat{Y} = \{y_{\text{target}}, b^*, o^*\}$ for the object under attack. In each image, we attack one ground-truth object chosen at random and assign it a target class $y_{\text{target}}$ drawn uniformly at random from the classes that are neither its own class nor present elsewhere in the image, so that a target-class prediction cannot come from another object of that class. In this configuration, we substitute the original class label $c^*$ with the target class $y_{\text{target}}$, while strictly preserving the ground-truth bounding box $b^*$ and objectness $o^*$. We then adopt a directed attack strategy that minimizes the training loss with respect to these targets:
\begin{equation}
\min_{\delta \in \Delta} J(\delta) = \mathcal{L}_{\text{det}}(f_{\text{surr}}(x + \delta), \hat{Y})
\end{equation}
where $\Delta = \{ \delta : \|\delta\|_\infty \leq \epsilon \}$ defines the feasible set of perturbations. By minimizing the training loss toward $\hat{Y}$, we compel the model to predict the target class at the correct spatial location.

\subsection{The GSOD Transformation}
\label{sec:gsod_transform}
To reconcile the conflicting requirements of spatial diversity and regression consistency, we propose \textbf{GSOD} (Grid Shuffling for Object Detection). We define a \textbf{stochastic view} $x'$ as a randomly transformed input $x$. By optimizing perturbations against these views rather than a single static input, the adversary learns  generic and robust features to transfer effectively to unknown black-box models.

The core of the GSOD transformation is a spatial grid permutation operator. Given an input image $x$, we partition the image into a regular grid of $N \times N$ patches of equal size $\frac{H}{N} \times \frac{W}{N}$, where $H \times W$ is the image size, and apply, for each view, a random permutation $\pi$ to these patches. Unlike random blocking strategies that limit rearrangement, this fixed-grid transformation allows for exhaustive global shuffling while remaining strictly rectilinear. To introduce scale invariance, we incorporate resize and padding. Formally, the transformation is defined as:
\begin{equation}
x' = \mathcal{T}_{GSOD}(x) = \text{Resize-Pad}(\text{Assemble}_{\pi}(\text{Grid}_{N \times N}(x))) .
\end{equation}

During the attack generation, we apply the same permutation $\pi$ to the regression targets. While the pseudo-target label $y_{\text{target}}$ is selected once and remains fixed throughout optimization, the bounding box targets are updated for each stochastic view, sliced at the grid boundaries into fragments, and each fragment is relocated alongside its corresponding image patch and treated as a distinct object target. This yields view-specific targets, ensuring that the optimization objective remains spatially consistent with the shuffled visual input. Moreover, these sliced fragments act as independent targets and are meant to push the optimization toward targeted features for each local patch, so that adversarial semantics are encoded at a sub-object level.

We build on the intuition that GSOD enhances transferability through two complementary effects. First, while typical block-based augmentations rely on random rectilinear cuts that leave residual context intact, by utilizing a uniform grid that enables unconstrained permutations, GSOD acts as a context-breaker optimizing the attack against \textbf{intrinsic, object-specific features} (\eg, local textures and shapes) that persist regardless of coordinates instead of contextual priors (\eg, background bias). Second, by avoiding rotation, GSOD preserves the strict axis-aligned structure required for valid bounding box regression. This combination is meant to produce adversarial perturbations that are both semantically robust (due to shuffling) and geometrically stable (due to axis-alignment).

\textbf{Relation to BSR.} GSOD keeps the core operation of BSR~\cite{wang2024boosting}, cutting the image into blocks and shuffling them, and changes it in three places for detection. (i)~BSR draws random split positions and shuffles within rows or columns, so part of the original layout survives. GSOD uses equal cells, so any permutation of the $N^2$ cells is valid and no row or column structure is preserved. (ii)~BSR also rotates blocks. GSOD does not: after rotation, an object's box can only be approximated by the axis-aligned hull of the rotated box, which is loose and includes background. (iii)~BSR was designed for classification and has no box targets. GSOD slices every box at the grid lines and moves each fragment with its cell as a separate target carrying $y_{\text{target}}$. For our BSR baseline, we transform the box coordinates alongside the image (Sec.~\ref{sec:baselines}), but the grid layout and the absence of rotation remain specific to GSOD. Change~(i) targets context removal, while (ii) and (iii) keep the detection loss well defined on every view.

\textbf{Gradient Estimation.} Following standard protocols for transfer-based attacks~\cite{dong2018boosting}, we optimize the adversarial perturbation using the Momentum Iterative Fast Gradient Sign Method (MI-FGSM) with a momentum decay factor $\mu$, integrating our GSOD transformation to compute the gradient expectation over $K$ stochastic views. The complete GSOD optimization algorithm pseudo-code is provided in Appendix~\ref{sec:pseudo_code}.

\section{Experimental Setup}
\label{sec:setup}

\subsection{Datasets and Evaluation Protocol}

We conduct evaluations on the \textbf{PASCAL VOC 2007 Test} set~\cite{everingham2010pascal} and the \textbf{MS COCO 2017 Validation} set~\cite{lin2014microsoft}. Following the official COCO evaluation protocol, we report the \textit{Mean Average Precision (mAP)} averaged over Intersection over Union (IoU) thresholds from 0.5 to 0.95, and \textit{Mean Average Recall (mAR)} with a maximum of 1000 detections per image, both computed against the original ground-truth annotations. A drop in these metrics means that the victim no longer detects the objects with their original class: they measure overall degradation and suppression of the source class, but they cannot tell whether the victim predicts the attacker's target class or simply fails. We therefore verify target injection separately with the Attack Success Rate (ASR) (Sec.~\ref{sec:targeted_verification}). We use mAP and mAR for the main benchmark because they follow a single standard protocol, whereas the definition of a successful targeted attack differs across the literature \cite{cai2023ensemble,cai2022context,nezami2021pick,sun2024targeted}, which makes ASR values hard to compare between works.
In this paper, we define ASR at threshold $t$ as the percentage of targeted ground-truth objects for which the victim model predicts at least one bounding box with the attacker's target class and an IoU $\ge t$ with the attacked ground-truth box. Following CAA~\cite{cai2022context} and EBAD~\cite{cai2023ensemble}, we use $t=0.3$. On PASCAL VOC, we keep only the predictions of the COCO-pretrained detectors that belong to the 20 VOC classes, and target classes are drawn from these 20 classes. Detailed sensitivity analyses regarding the stability of ASR across varying thresholds are provided in Appendix~\ref{sec:asr_extended}.

\subsection{Victim Model Suite}
To simulate a robust black-box environment, we compile a diverse suite of 10 victim models spanning distinct architectures. The suite includes \textbf{CNN-based two-stage detectors} (Faster R-CNN~\cite{ren2015faster}, Sparse R-CNN~\cite{sun2021sparse}), \textbf{CNN-based one-stage detectors} (YOLOv3~\cite{redmon2018yolov3}, YOLOX~\cite{ge2021yolox}, FCOS~\cite{tian2019fcos}), \textbf{Transformer-based detectors} (DETR~\cite{carion2020end}, DINO~\cite{zhang2023dino}), and \textbf{two-stage detectors with modern backbones} (Mask R-CNN~\cite{he2017mask} with Swin-Transformer~\cite{liu2021swin}, ViTDet~\cite{li2022exploring} and ConvNeXt~\cite{liu2022convnet} backbones). All models are sourced from the MMDetection framework  \cite{chen2019mmdetection} and were pre-trained on MS COCO.

\subsection{Baselines and Control Strategy}
\label{sec:baselines}
We benchmark GSOD against state-of-the-art input transformations, including BSR~\cite{wang2024boosting}, SSA~\cite{long2022frequency}, SIA~\cite{wang2023structure} and OPS~\cite{guo2025boosting}. To adapt these methods for OD, we extended their logic to transform the bounding box coordinates alongside the image.
Additionally, we evaluate the RRB augmentation (employed in OSFD~\cite{ding2024transferable}). A visual comparison of these transformation strategies is provided in Fig.~\ref{fig:all_transforms}. To assess performance on the targeted objective, we also evaluate against leading targeted misclassification attacks for OD, specifically TOG~\cite{chow2020adversarial}, CAA~\cite{cai2022context}, and EBAD~\cite{cai2023ensemble}. 

Consistent with the limitations identified in Sec.~\ref{sec:related}, we exclude cross-category mixing (\eg, Admix~\cite{wang2021admix}) and generative transformations (\eg, TVIA~\cite{hu2025enhancing}, STM~\cite{ge2023improving}). The former is ill-posed for detection scenes, while the latter rely on classification-specific auxiliary models that cannot be adapted to the detection task without complete re-engineering. Additionally, certain targeted attacks from the literature are omitted from our benchmark: ZQA~\cite{cai2022zero} and Targeted Context Attack~\cite{sun2024targeted} lack publicly available source code, while Pick-Object~\cite{nezami2021pick} is strictly a white-box method, rendering them incompatible with an image-specific black-box transferability benchmark. RCEN~\cite{ding2024improving} has no released code, and the code of AugTrans~\cite{pandey2026augtrans} has not been released yet. The attacks of Ding \etal~\cite{ding2024adversarial,ding2025improving}, NumbOD~\cite{zhou2025numbod} and T-SEA~\cite{huang2023t} address untargeted, white-box or patch-based settings that do not match our benchmark.

\subsection{Implementation Details}
\textbf{Attack Hyperparameters.} We employ the Momentum Iterative Fast Gradient Sign Method (MI-FGSM) for all attacks. Following standard high-transferability protocols, we set the maximum perturbation budget $\epsilon = 20$ (pixel scale $[0, 255]$), the number of iterations $T=50$, the momentum decay factor $\mu=1.0$, and the update step size $\alpha = 3(\epsilon / T) = 1.2$. This budget is large and is kept for comparability with prior work. At $\epsilon=8$ on MS COCO, GSOD still obtains the lowest mAP on all eight black-box victims (mean mAP 29.1\% vs.\ 34.6\% for CAA; Appendix~\ref{sec:extended_budgets}), which also reports perceptual distances.

\textbf{Transformation Configurations.} All input transformations (GSOD, BSR, SIA, SSA, OPS and RRB) run inside the same attack loop and average gradients over the same number of stochastic views per iteration, $K=3$, so every transformation receives the same gradient budget per image. Apart from the number of views, each baseline keeps the hyperparameters published by its authors. For OPS~\cite{guo2025boosting}, we adopt the configuration OPS(15, 3, 3). For GSOD, we adopt a grid size of $N=4$ and average gradients over $K=3$ stochastic views per iteration. For the resize and pad component, we utilize a minimum scale of $s_{min}=0.85$ of the dimensions of the original image. 

Comprehensive sensitivity analyses justifying our hyperparameter choices for the perturbation budget ($\epsilon$), optimization iterations ($T$), grid granularity ($N \times N$), the number of stochastic views ($K$) and step size ($\alpha$) and an empirical analysis of the computational execution cost associated with each method are detailed in Appendix~\ref{sec:hyperparameter}. Extended evaluations under alternate budgets ($\epsilon = 16$ and $\epsilon = 8$) are provided in Appendix~\ref{sec:extended_budgets}.

\textbf{Optimization Protocol.} To ensure a fair comparison, we standardize the optimization protocol across all transformation baselines. We employ the surrogate ensemble weighting strategy proposed in EBAD~\cite{cai2023ensemble}, and for all comparative evaluations against baselines, we use a surrogate ensemble of Faster R-CNN (ResNet-50) and YOLOv3 (DarkNet-53). For every baseline, input transformations (GSOD, BSR, etc.) and targeted method (EBAD, CAA), we optimize adversarial examples against this exact same ensemble. The targeted attacks TOG, CAA and EBAD keep their own loss functions, to which we add momentum. Appendix~\ref{sec:hyperparameter} reports the resulting generation time per image: GSOD takes 50.0 seconds, slower than TOG (14.2 s) and EBAD (32.5 s) but faster than CAA (90.9 s).

\section{Results and Analysis}
\label{sec:results}

\subsection{Verification of Targeted Class Injection}
\label{sec:targeted_verification}

To verify that GSOD explicitly forces the victim model to predict the specific target label $y_{\text{target}}$ rather than merely causing untargeted disruption (a distinction that mAP cannot capture), we analyze the Attack Success Rate (ASR) at an IoU threshold of 0.3, following the protocol of CAA~\cite{cai2022context} and EBAD~\cite{cai2023ensemble}. We compare our method against EBAD~\cite{cai2023ensemble} and CAA~\cite{cai2022context}, the current state-of-the-art for targeted misclassification attacks for OD.

Table~\ref{tab:asr_verification} shows that GSOD reaches the targeted objective across a more diverse set of architectures than EBAD and CAA. While CAA and EBAD achieve high injection rates on white-box surrogates, they fail to transfer the target class to multiple black-box models (\eg, dropping to 3.9\% on ViTDet). In contrast, GSOD transfers the target class to every unseen architecture, from 79.4\% on FCOS to 29.5\% on ViTDet, the hardest victim, confirming that our method generates transferable, semantics-specific features. GSOD is designed for the black-box setting: it optimizes over shuffled views rather than the clean input, so it fits the surrogates less tightly than CAA and EBAD. Its white-box ASR is therefore lower (87.6\% on Faster R-CNN and 77.1\% on YOLOv3). This table is our evidence that the attack is targeted. The mAP and mAR comparisons that follow measure how strongly the original detections are suppressed, which a targeted attack requires but which an untargeted attack can also achieve.

ASR depends on the IoU threshold. GSOD often splits the attacked object into several smaller target-class boxes, and these fragments can fall below a strict overlap threshold even when the source class has disappeared (Appendix~\ref{sec:asr_extended}). The threshold of 0.3 used by CAA and EBAD tolerates part of this fragmentation while still requiring the target prediction to overlap the attacked object. Qualitative visual examples of the generated adversarial examples across all methods are detailed in Appendix~\ref{sec:qualitative_visualizations}.

\begin{table}[t]
\centering
\caption{Attack Success Rate (ASR \%) at IoU$\ge$0.3 on PASCAL VOC. Attacks were generated using a surrogate ensemble of Faster R-CNN and YOLOv3.}
\label{tab:asr_verification}
{\footnotesize
\setlength{\tabcolsep}{8pt}
\begin{tabular}{l|ccc}
\toprule
\textbf{Victim Model} & \textbf{CAA} & \textbf{EBAD} & \textbf{GSOD (Ours)} \\
\midrule
\textbf{Faster R-CNN} & 82.7 & \textbf{99.8} & 87.6 \\
\textbf{YOLOv3}       & 92.3 & \textbf{99.8} & 77.1 \\
\textbf{ConvNeXt}     & 8.2  & 17.9          & \textbf{70.6} \\
\textbf{DETR}         & 20.4 & 56.4          & \textbf{76.1} \\
\textbf{DINO}         & 21.5 & 28.7          & \textbf{47.1} \\
\textbf{FCOS}         & 27.6 & 48.1          & \textbf{79.4} \\
\textbf{Sparse R-CNN} & 24.0 & 51.1          & \textbf{73.0} \\
\textbf{Swin}         & 9.3  & 17.3          & \textbf{70.6} \\
\textbf{ViTDet}       & 3.2  & 3.9           & \textbf{29.5} \\
\textbf{YOLOX}        & 5.8  & 8.8           & \textbf{54.4} \\
\bottomrule
\end{tabular}%
}
\end{table}

\subsection{Comparison with Targeted Misclassification Attacks}
Table~\ref{tab:combined_missclassification} benchmarks GSOD against leading targeted misclassification attacks (TOG~\cite{chow2020adversarial}, CAA~\cite{cai2022context}, EBAD~\cite{cai2023ensemble}) on PASCAL VOC and MS COCO. GSOD obtains the lowest mean mAP on both benchmarks. On PASCAL VOC, it achieves a global mean mAP of \textbf{16.7\%}, a substantial improvement over the nearest competitor, CAA (38.7\%). This performance trend extends to the MS COCO dataset, where GSOD maintains the lowest mean mAP of \textbf{18.2\%} compared to CAA's 27.5\%. GSOD is more robust to architectural shifts; while methods like CAA and EBAD struggle to transfer from CNN-based surrogates to Transformer-based victims, GSOD remains effective (31.0\% mAP for CAA on DETR against \textbf{6.6\%} for GSOD). This trend holds on MS COCO, where GSOD outperforms CAA on unseen backbones by wide margins (\eg, \textbf{9.2\%} vs. 19.7\% on DETR). CAA slightly outperforms GSOD on the white-box surrogates of MS COCO, since GSOD optimizes over shuffled views rather than the clean input, but CAA transfers much less well to black-box architectures. These results are consistent with our hypothesis that decoupling spatial context generates more transferable features than loss engineering alone. We attribute the behaviour of GSOD to its grid shuffling, which we expect to push the attack toward object-intrinsic features. The advantage holds across object scales: on MS COCO, GSOD obtains the lowest mean mAP on small, medium and large objects, reducing $mAP_l$ to 21.8\% against 29.2\% for BSR and 47.0\% for CAA (Appendix~\ref{sec:scale_breakdown}).

Furthermore, the significant reduction in mAR confirms that GSOD effectively induces detection failures. While CAA maintains a relatively high mAR on black-box models (\eg, 54.3\% on DETR), implying that the object is still detected, GSOD suppresses mAR from 75.7\% to 29.5\%. Most of the original detections are therefore lost, and Table~\ref{tab:asr_verification} shows that on this model the target class is predicted for 76.1\% of the attacked objects.

\begin{table}[t]
\centering
\caption{Comparison with Targeted Misclassification Attacks on PASCAL VOC and MS COCO. Results reported as \textbf{mAP / mAR} (\%). Lower is better. Attacks were generated using a surrogate ensemble of Faster R-CNN and YOLOv3.}
\label{tab:combined_missclassification}
{\footnotesize
\setlength{\tabcolsep}{5pt}
\begin{tabular}{l|ccccc}
\toprule
\multicolumn{6}{c}{\textbf{PASCAL VOC}} \\
\midrule
\textbf{Model} & \textbf{Benign} & \textbf{TOG} & \textbf{CAA} & \textbf{EBAD} & \textbf{GSOD (Ours)} \\
\midrule
Faster R-CNN & 50.7 / 64.0 & 16.3 / 30.2 & 4.4 / 25.0 & 13.8 / 26.0 & \textbf{3.0 / 17.5} \\
YOLOv3 & 48.4 / 60.6 & 14.2 / 32.7 & 4.6 / 25.7 & 12.6 / 28.4 & \textbf{4.5 / 24.6} \\
\midrule
FCOS & 57.7 / 72.6 & 42.3 / 61.5 & 39.2 / 60.5 & 41.8 / 61.3 & \textbf{8.7 / 34.6} \\
Sparse R-CNN & 58.7 / 74.7 & 41.3 / 63.1 & 39.0 / 62.8 & 40.2 / 62.3 & \textbf{10.8 / 34.8} \\
YOLOX & 66.1 / 75.7 & 55.9 / 66.5 & 54.7 / 66.8 & 56.2 / 66.7 & \textbf{22.1 / 44.4} \\
DETR & 58.0 / 75.7 & 30.9 / 52.9 & 31.0 / 54.3 & 27.8 / 50.2 & \textbf{6.6 / 29.5} \\
ConvNeXt & 60.3 / 70.5 & 47.6 / 59.0 & 46.5 / 59.3 & 47.5 / 59.3 & \textbf{14.1 / 34.2} \\
Swin & 60.4 / 70.9 & 48.2 / 60.1 & 46.1 / 59.5 & 48.0 / 60.1 & \textbf{14.2 / 36.2} \\
ViTDet & 66.3 / 75.8 & 57.4 / 67.4 & 56.8 / 67.4 & 57.7 / 67.7 & \textbf{33.0 / 50.6} \\
DINO & 70.1 / 83.2 & 64.8 / 79.5 & 64.9 / 79.8 & 64.8 / 79.5 & \textbf{49.9 / 74.3} \\
\midrule
\textbf{Mean} & 59.7 / 72.4 & 41.9 / 57.3 & 38.7 / 56.1 & 41.0 / 56.1 & \textbf{16.7 / 38.1} \\
\bottomrule
\end{tabular}
\\[6pt]
\begin{tabular}{l|ccccc}
\toprule
\multicolumn{6}{c}{\textbf{MS COCO}} \\
\midrule
\textbf{Model} & \textbf{Benign} & \textbf{TOG} & \textbf{CAA} & \textbf{EBAD} & \textbf{GSOD (Ours)} \\
\midrule
Faster R-CNN & 37.4 / 51.7 & 14.3 / 22.7 & \textbf{4.1 / 15.8} & 11.4 / 18.5 & 5.4 / 17.0 \\
YOLOv3 & 30.8 / 43.0 & 14.4 / 23.8 & \textbf{5.1 / 15.4} & 12.0 / 19.5 & 5.5 / 18.3 \\
\midrule
FCOS & 42.3 / 60.1 & 29.0 / 44.7 & 27.3 / 46.2 & 28.5 / 44.8 & \textbf{13.2 / 32.7} \\
Sparse R-CNN & 44.2 / 61.7 & 28.8 / 44.5 & 27.8 / 45.9 & 28.2 / 44.6 & \textbf{14.4 / 31.7} \\
YOLOX & 49.1 / 62.4 & 38.5 / 50.2 & 38.0 / 51.2 & 39.0 / 51.2 & \textbf{25.3 / 41.3} \\
DETR & 39.9 / 56.1 & 22.9 / 36.4 & 19.7 / 35.1 & 20.4 / 33.5 & \textbf{9.2 / 25.3} \\
ConvNeXt & 46.2 / 59.0 & 33.4 / 43.4 & 32.6 / 44.6 & 33.9 / 44.3 & \textbf{17.9 / 31.9} \\
Swin & 46.0 / 59.2 & 33.9 / 44.5 & 32.6 / 45.1 & 34.3 / 45.4 & \textbf{19.5 / 33.8} \\
ViTDet & 51.5 / 63.2 & 40.4 / 50.6 & 40.0 / 51.6 & 41.4 / 51.7 & \textbf{31.2 / 43.2} \\
DINO & 57.3 / 77.0 & 47.5 / 67.8 & 48.1 / 68.6 & 48.1 / 68.4 & \textbf{40.5 / 63.4} \\
\midrule
\textbf{Mean} & 44.5 / 59.3 & 30.3 / 42.9 & 27.5 / 42.0 & 29.7 / 42.2 & \textbf{18.2 / 33.9} \\
\bottomrule
\end{tabular}
}
\end{table}

\subsection{Adaptability Relative to Classification-Centric Transformations}
Having compared GSOD with specialized targeted detection attacks, we conduct an additional evaluation to isolate the efficacy of its core mechanism. Specifically, we benchmark the GSOD transformation against general-purpose input transformations originally designed for classification (BSR~\cite{wang2024boosting}, SIA~\cite{wang2023structure}, SSA~\cite{long2022frequency}, OPS~\cite{guo2025boosting}, and the RRB augmentation~\cite{ding2024transferable}) by applying them within the exact same targeted detection framework.

As evaluated in Table~\ref{tab:combined_transforms}, GSOD is better adapted to the detection task than these classification methods. It achieves a mean mAP of \textbf{16.7\%} on PASCAL VOC compared to 26.4\% for the nearest competitor, BSR. This gap is mirrored on MS COCO, where GSOD achieves an \textbf{18.2\%} mean mAP versus BSR's 22.9\%. GSOD is effective on regression-sensitive anchor-free models; on FCOS (PASCAL VOC), it suppresses mAP to \textbf{8.7\%} versus BSR's 19.6\% and SIA's 23.0\%.

A pattern emerges on PASCAL VOC: transformations that disrupt spatial coherence via block-wise manipulation (GSOD, BSR, SIA) outperform those relying on frequency (SSA) or geometric distortion (RRB, OPS). On MS COCO the gap is smaller, with SIA and RRB tied at 25.2\% mean mAP. This suggests that block-based transformations help the attack separate object gradients from the global spatial context, so that the perturbation acts at the local object level rather than at the scene level. However, among these block-based methods, GSOD outperforms BSR, which we attribute to the structural completeness of its shuffling. BSR relies on randomly selected blocks varying in size, structurally preventing a complete rearrangement of the image content. In contrast, GSOD employs a regular grid of uniform patches, which allows for a complete and arbitrary global permutation of the input space. This exhaustive shuffling removes more of the scene layout than BSR's partial manipulation, which we expect to make the adversarial gradients less dependent on that layout.

\begin{table}[t]
\centering
\caption{Comparison with Input Transformation Methods on PASCAL VOC and MS COCO. Results reported as \textbf{mAP / mAR} (\%). Lower is better. Attacks were generated using a surrogate ensemble of Faster R-CNN and YOLOv3.}
\label{tab:combined_transforms}
{\scriptsize
\setlength{\tabcolsep}{3.2pt}
\begin{tabular}{l|ccccccc}
\toprule
\multicolumn{8}{c}{\textbf{PASCAL VOC}} \\
\midrule
\textbf{Model} & \textbf{Benign} & \textbf{BSR} & \textbf{SIA} & \textbf{SSA} & \textbf{OPS} & \textbf{RRB} & \textbf{GSOD (Ours)} \\
\midrule
Faster R-CNN & 50.7 / 64.0 & 13.7 / 29.7 & 13.1 / 28.2 & 14.7 / 28.6 & 24.6 / 41.7 & 16.8 / 29.8 & \textbf{3.0 / 17.5} \\
YOLOv3 & 48.4 / 60.6 & 15.5 / 33.9 & 8.4 / \textbf{24.2} & 10.8 / 28.4 & 12.3 / 30.4 & 12.3 / 30.4 & \textbf{4.5} / 24.6 \\
\midrule
FCOS & 57.7 / 72.6 & 19.6 / 44.1 & 23.0 / 49.7 & 30.4 / 55.6 & 27.6 / 50.3 & 31.4 / 55.2 & \textbf{8.7 / 34.6} \\
Sparse R-CNN & 58.7 / 74.7 & 21.4 / 44.9 & 24.8 / 49.4 & 29.8 / 56.1 & 28.4 / 53.6 & 31.4 / 57.2 & \textbf{10.8 / 34.8} \\
YOLOX & 66.1 / 75.7 & 33.3 / 51.4 & 42.6 / 58.2 & 45.2 / 58.8 & 45.6 / 57.9 & 45.5 / 58.5 & \textbf{22.1 / 44.4} \\
DETR & 58.0 / 75.7 & 18.2 / 39.1 & 19.7 / 39.8 & 22.2 / 43.6 & 27.5 / 50.8 & 23.6 / 45.8 & \textbf{6.6 / 29.5} \\
ConvNeXt & 60.3 / 70.5 & 23.9 / 42.3 & 29.9 / 47.9 & 36.7 / 51.3 & 35.4 / 47.5 & 35.9 / 50.5 & \textbf{14.1 / 34.2} \\
Swin & 60.4 / 70.9 & 24.7 / 43.8 & 31.0 / 49.5 & 38.1 / 53.1 & 35.3 / 48.7 & 37.0 / 51.8 & \textbf{14.2 / 36.2} \\
ViTDet & 66.3 / 75.8 & 40.2 / 55.5 & 47.8 / 61.2 & 50.6 / 62.3 & 47.3 / 57.9 & 49.7 / 60.6 & \textbf{33.0 / 50.6} \\
DINO & 70.1 / 83.2 & 53.9 / 75.1 & 60.3 / 77.8 & 60.7 / 77.2 & 58.3 / \textbf{74.2} & 60.5 / 76.7 & \textbf{49.9} / 74.3 \\
\midrule
\textbf{Mean} & 59.7 / 72.4 & 26.4 / 46.0 & 30.1 / 48.6 & 33.9 / 51.5 & 34.2 / 51.3 & 34.4 / 51.7 & \textbf{16.7 / 38.1} \\
\bottomrule
\end{tabular}
\\[6pt]
\begin{tabular}{l|ccccccc}
\toprule
\multicolumn{8}{c}{\textbf{MS COCO}} \\
\midrule
\textbf{Model} & \textbf{Benign} & \textbf{BSR} & \textbf{SIA} & \textbf{SSA} & \textbf{OPS} & \textbf{RRB} & \textbf{GSOD (Ours)} \\
\midrule
Faster R-CNN & 37.4 / 51.7 & 13.3 / 24.1 & 12.8 / 22.4 & 13.2 / 21.4 & 20.1 / 32.3 & 14.1 / 22.0 & \textbf{5.4 / 17.0} \\
YOLOv3 & 30.8 / 43.0 & 14.7 / 26.3 & 9.7 / 19.9 & 11.4 / 20.2 & 10.9 / 20.4 & 11.1 / 19.8 & \textbf{5.5 / 18.3} \\
\midrule
FCOS & 42.3 / 60.1 & 18.3 / 35.5 & 21.8 / 38.9 & 24.0 / 40.8 & 21.3 / 41.3 & 22.8 / 38.4 & \textbf{13.2 / 32.7} \\
Sparse R-CNN & 44.2 / 61.7 & 19.6 / 35.8 & 22.1 / 37.5 & 24.1 / 40.5 & 22.6 / 41.7 & 23.2 / 38.9 & \textbf{14.4 / 31.7} \\
YOLOX & 49.1 / 62.4 & 28.3 / 42.2 & 33.4 / 46.4 & 33.9 / 45.6 & 34.0 / 47.6 & 32.5 / 43.7 & \textbf{25.3 / 41.3} \\
DETR & 39.9 / 56.1 & 16.1 / 29.5 & 17.6 / 29.9 & 19.3 / 32.2 & 20.2 / 36.8 & 19.6 / 32.7 & \textbf{9.2 / 25.3} \\
ConvNeXt & 46.2 / 59.0 & 22.3 / 35.3 & 26.4 / 38.5 & 28.0 / 37.7 & 26.7 / 38.0 & 25.6 / 34.7 & \textbf{17.9 / 31.9} \\
Swin & 46.0 / 59.2 & 22.9 / 36.0 & 27.4 / 39.9 & 29.0 / 39.3 & 26.7 / 39.2 & 26.5 / 36.1 & \textbf{19.5 / 33.8} \\
ViTDet & 51.5 / 63.2 & 32.8 / 44.3 & 36.7 / 47.8 & 36.9 / 47.0 & 35.1 / 46.0 & 33.8 / \textbf{42.9} & \textbf{31.2} / 43.2 \\
DINO & 57.3 / 77.0 & 40.8 / \textbf{63.3} & 44.3 / 65.6 & 44.4 / 65.7 & 46.0 / 67.7 & 42.6 / 63.5 & \textbf{40.5} / 63.4 \\
\midrule
\textbf{Mean} & 44.5 / 59.3 & 22.9 / 37.2 & 25.2 / 38.7 & 26.4 / 39.0 & 26.4 / 41.1 & 25.2 / 37.3 & \textbf{18.2 / 33.9} \\
\bottomrule
\end{tabular}
}
\end{table}

\subsection{Ablation Study}
\label{sec:ablation}
To quantify the contribution of each component within the GSOD framework, we conduct a progressive, ablation study on MS COCO. Starting with the full GSOD attack (resize, shuffle and MI-FGSM), we sequentially remove components to isolate their marginal contribution to transferability.

In Table~\ref{tab:ablation_component}, the \textbf{Full Method} delivers the strongest attack on all black-box victims, while removing resize slightly helps on the two white-box surrogates. Removing resize and pad reduces transferability (Mean mAP $18.2\% \to 21.4\%$), which indicates that resizing adds useful stochasticity.

\begin{table}[ht]
\centering
\caption{Progressive Ablation Study on MS COCO. Results are reported as \textbf{mAP / mAR} (\%). Columns represent the sequential removal of components. The \textbf{Full Method} (leftmost) represents the complete GSOD attack. \textbf{(-) Attack} represents the benign baseline. Attacks were generated using a surrogate ensemble of Faster R-CNN and YOLOv3.}
\label{tab:ablation_component}
\setlength{\tabcolsep}{2pt}
{\scriptsize
\begin{tabular}{lccccc}
\toprule
\textbf{Model} & \textbf{Full Method} & \textbf{(-) Resize} & \textbf{(-) Shuffle} & \textbf{(-) Momentum} & \textbf{(-) Attack} \\
\tiny{(Current Step)} & \tiny{GSOD} & \tiny{No Resize} & \tiny{No Aug} & \tiny{No MIM} & \tiny{Benign} \\
\midrule
Faster R-CNN & 5.4 / \textbf{17.0} & \textbf{5.2 / 17.0} & 14.0 / 22.4 & 14.4 / 23.4 & 37.4 / 51.7 \\
YOLOv3 & 5.5 / 18.3 & \textbf{5.3 / 17.9} & 14.3 / 23.6 & 13.7 / 23.3 & 30.8 / 43.0 \\
\midrule
FCOS & \textbf{13.2 / 32.7} & 16.7 / 36.3 & 28.9 / 45.0 & 32.7 / 49.5 & 42.3 / 60.1 \\
Sparse R-CNN & \textbf{14.4 / 31.7} & 17.5 / 35.2 & 28.8 / 44.7 & 32.9 / 50.0 & 44.2 / 61.7 \\
YOLOX & \textbf{25.3 / 41.3} & 30.4 / 45.4 & 38.3 / 50.0 & 42.6 / 55.0 & 49.1 / 62.4 \\
DETR & \textbf{9.2 / 25.3} & 10.7 / 27.2 & 22.8 / 36.2 & 25.1 / 39.5 & 39.9 / 56.1 \\
ConvNeXt & \textbf{17.9 / 31.9} & 23.2 / 36.9 & 33.1 / 43.1 & 37.9 / 49.0 & 46.2 / 59.0 \\
Swin & \textbf{19.5 / 33.8} & 24.8 / 38.8 & 33.7 / 44.4 & 38.7 / 50.3 & 46.0 / 59.2 \\
ViTDet & \textbf{31.2 / 43.2} & 36.0 / 47.8 & 40.3 / 50.4 & 46.3 / 57.1 & 51.5 / 63.2 \\
DINO & \textbf{40.5 / 63.4} & 43.8 / 65.7 & 47.6 / 67.7 & 52.2 / 72.4 & 57.3 / 77.0 \\
\midrule
\textbf{Mean} & \textbf{18.2 / 33.9} & 21.4 / 36.8 & 30.2 / 42.8 & 33.7 / 47.0 & 44.5 / 59.3 \\
\bottomrule
\end{tabular}%
}
\end{table}

The largest degradation of the attack occurs upon the removal of the grid shuffling mechanism. Without shuffling, the attack degrades (Mean mAP from 21.4\% to 30.2\%). This identifies \textbf{Grid Shuffling} as the main component of GSOD; the largest drops appear on unseen detectors such as DETR ($10.7\% \to 22.8\%$) and FCOS ($16.7\% \to 28.9\%$). Finally, removing momentum further weakens the attack (Mean mAP $30.2\% \to 33.7\%$), so momentum also contributes, though less than shuffling.

\subsection{Architectural Insights}
\label{sec:architectural_insights}
While our primary benchmarks utilize a fixed minimal ensemble (Faster R-CNN and YOLOv3), we conduct a separate ablation study to investigate how surrogate architecture influences attack transferability. We construct two progressive ensembles with opposing initialization strategies to isolate the impact of backbone versus detection head diversity:

\begin{enumerate}
    \item \textbf{The Dense-Head Ensemble} is initialized with CNN-based detectors (YOLOv3, Faster R-CNN) and progressively integrates modern backbones (\eg, Mask R-CNN with Swin, ViTDet and ConvNeXt backbones). This strategy prioritizes stable regression gradients while maximizing backbone diversity.
    \item \textbf{The Query-Head Ensemble} initializes with Transformer-based detectors (DETR, DINO) that rely on sparse object queries, before adding CNN architectures (Faster R-CNN, Mask R-CNN with Swin backbone and YOLOv3).
\end{enumerate}

The results in Table~\ref{tab:ensemble_cnn} and Table~\ref{tab:ensemble_transfo} reveal a notable efficiency gap. The Dense-Head Ensemble achieves high transferability immediately; with just two models, it reaches a Mean mAP of 16.7\%. In contrast, the Query-Head Ensemble begins with weaker transferability (Mean mAP 40.5\%) and lags behind, requiring additional CNN priors to reach comparable performance levels (converging to 10.9\% vs 5.9\% mAP for the Dense strategy). We attribute this to two factors. First, the mechanics of the detection head appear to play an important role; Transformer-based heads (\eg, DETR) rely on sparse object queries, generating gradients that are highly specific and prone to overfitting as observed in classification-based ViT attacks~\cite{zhang2023transferable, ming2024boosting}. Second, this experiment highlights that \textbf{backbone diversity outperforms head diversity} in ensemble construction. The success of the Dense-Head strategy stems from integrating distinct feature extractors (ResNet~\cite{he2016deep}, Swin, ConvNeXt and Darknet) under the umbrella of stable, dense-prediction heads. We hypothesize that varying the detection head paradigm introduces gradient conflict rather than synergy. This suggests that optimal ensembles should prioritize diversifying backbones while utilizing stable, regression-friendly CNN heads to maximize transferability.

\begin{table}[ht]
\centering
\caption{Progressive Ensemble Results (The Dense-Head Ensemble) on PASCAL VOC. Results are \textbf{mAP / mAR} (\%). Lower is better. Models above the middle line are sequentially added to the surrogate ensemble (\textit{italics} to indicate white-box evaluations).}
\label{tab:ensemble_cnn}
\setlength{\tabcolsep}{4pt}
{\scriptsize
\begin{tabular}{lccccc}
\toprule
\textbf{Victim Models} & \textbf{Step 1} & \textbf{Step 2} & \textbf{Step 3} & \textbf{Step 4} & \textbf{Step 5} \\ \tiny{Cumulated Surrogates:} & \tiny{YOLOv3} & \tiny{+Faster R-CNN} & \tiny{+Mask R-CNN} & \tiny{+Mask R-CNN} & \tiny{+Mask R-CNN} \\
\tiny{Backbone:} & \tiny{Darknet} & \tiny{ResNet} & \tiny{Swin} & \tiny{ViTDet} & \tiny{ConvNeXt} \\
\midrule
YOLOv3 & \textit{4.1 / 24.3} & \textit{4.5 / 24.6} & \textit{2.0 / 20.2} & \textit{2.1 / 20.6} & \textit{2.0 / 20.3} \\
Faster R-CNN & 19.1 / 38.4 & \textit{3.0 / 17.5} &\textit{ 2.2 / 16.8} & \textit{2.2 / 17.1} & \textit{2.2 / 16.5} \\
Swin & 29.1 / 48.3 & 14.2 / 36.2 & \textit{2.8 / 18.3} & \textit{2.7 / 17.7} & \textit{2.4 / 17.0} \\
ViTDet & 44.7 / 58.8 & 33.0 / 50.6 & 22.4 / 41.9 & \textit{4.8 / 22.1} & \textit{4.5 / 21.6} \\
ConvNeXt & 30.2 / 47.7 & 14.1 / 34.2 & 4.8 / 23.1 & 3.7 / 20.6 & \textit{1.8 / 15.4} \\
\midrule
FCOS & 25.2 / 50.9 & 8.7 / 34.6 & 5.8 / 31.4 & 4.9 / 29.3 & 4.3 / 28.0 \\
Sparse R-CNN & 26.1 / 51.4 & 10.8 / 34.8 & 7.3 / 30.6 & 6.3 / 28.6 & 5.6 / 27.1 \\
YOLOX & 37.0 / 56.0 & 22.1 / 44.4 & 12.0 / 36.3 & 8.6 / 32.2 & 7.1 / 30.0 \\
DETR & 25.6 / 50.4 & 6.6 / 29.5 & 4.5 / 28.4 & 4.0 / 27.1 & 3.7 / 26.6 \\
DINO & 58.5 / 77.2 & 49.9 / 74.3 & 37.3 / 68.9 & 28.3 / 63.9 & 24.9 / 62.0 \\
\midrule
\textbf{Mean} & 30.0 / 50.3 & 16.7 / 38.1 & 10.1 / 31.6 & 6.8 / 27.9 & 5.9 / 26.5 \\
\bottomrule
\end{tabular}%
}
\end{table}

\begin{table}[ht]
\centering
\caption{Progressive Ensemble Results (The Query-Head Ensemble) on PASCAL VOC. Results are \textbf{mAP / mAR} (\%). Lower is better. Models above the middle line are sequentially added to the surrogate ensemble (\textit{italics} to indicate white-box evaluations).}
\label{tab:ensemble_transfo}
\setlength{\tabcolsep}{4pt}
{\scriptsize
\begin{tabular}{lccccc}
\toprule
\textbf{Victim Models} & \textbf{Step 1} & \textbf{Step 2} & \textbf{Step 3} & \textbf{Step 4} & \textbf{Step 5} \\
\tiny{Cumulated Surrogates:} & \tiny{DETR} & \tiny{+DINO} & \tiny{+YOLOv3} & \tiny{+Faster R-CNN} & \tiny{+Mask R-CNN} \\
\tiny{Backbone:} & \tiny{ResNet} & \tiny{Swin} & \tiny{Darknet} & \tiny{ResNet} & \tiny{Swin} \\
\midrule
DETR & \textit{15.9 / 41.6} & \textit{13.1 / 36.9} & \textit{10.5 / 35.0} & \textit{6.0 / 29.4} & \textit{4.5 / 27.3} \\
DINO & 64.3 / 79.6 & \textit{40.7 / 70.0} & \textit{35.8 / 67.4} & \textit{28.0 / 62.7} & \textit{20.8 / 58.1} \\
YOLOv3 & 37.3 / 51.1 & 34.3 / 48.6 & \textit{13.9 / 35.3} & \textit{9.8 / 31.2} & \textit{7.0 / 28.4} \\
Faster R-CNN & 21.0 / 40.8 & 18.2 / 37.8 & 14.7 / 34.6 & \textit{5.6 / 23.9} & \textit{4.1 / 21.2} \\
Swin & 43.7 / 58.3 & 31.7 / 50.3 & 23.5 / 43.4 & 15.3 / 36.1 & \textit{5.4 / 23.7} \\
\midrule
FCOS & 35.8 / 58.2 & 30.1 / 55.4 & 23.3 / 50.1 & 13.2 / 40.6 & 8.8 / 35.6 \\
Sparse R-CNN & 33.6 / 58.9 & 28.0 / 54.7 & 22.0 / 48.9 & 13.8 / 39.6 & 9.4 / 34.4 \\
YOLOX & 53.8 / 66.6 & 46.0 / 61.3 & 36.4 / 54.9 & 25.8 / 46.6 & 17.1 / 40.3 \\
ConvNeXt & 44.5 / 58.5 & 32.6 / 49.8 & 24.2 / 43.3 & 14.7 / 34.9 & 7.8 / 27.2 \\
ViTDet & 55.3 / 66.7 & 46.3 / 60.2 & 40.1 / 55.6 & 32.6 / 50.0 & 23.8 / 43.1 \\

\midrule
\textbf{Mean} & 40.5 / 58.0 & 32.1 / 52.5 & 24.4 / 46.9 & 16.5 / 39.5 & 10.9 / 33.9 \\
\bottomrule
\end{tabular}%
}
\end{table}

\section{Conclusion}
\label{sec:conclusion}

In this work, we addressed the challenging problem of targeted adversarial attack transferability in Object Detection (OD). Our experiments show that input transformations transfer better than loss-based engineering, but that the adaptation of classification methods (\eg, BSR) remains suboptimal, which we attribute to their failure to effectively decouple the targeted object from its surrounding context and to the disruption of the spatial coherence required for stable localization. To overcome this, we introduced \textbf{GSOD}, which adapts block shuffling to detection by permuting a uniform grid without rotation and slicing the box targets along the grid. Breaking the scene layout in this way is meant to push the attack optimization toward local object features. This approach generates transferable adversarial perturbations while preserving the structural integrity of local features during the optimization process. Our extensive evaluations across a diverse suite of 10 object detectors show that GSOD transfers the target class to more unseen detectors than CAA and EBAD, and degrades unseen detectors more than both classification-based transformations (\eg, BSR) and loss-based attacks (\eg, EBAD, CAA), while its white-box success remains high (ASR between 77.1\% and 87.6\%).

Furthermore, our architectural transferability analysis on diverse object detectors leads to two observations about surrogate selection. First, CNN-based detection heads provide more stable surrogates than query-based Transformer heads. Second, backbone diversity is the main driver of ensemble transferability. In our experiments, structure-aware input transformations and ensembles that maximize backbone diversity while keeping stable CNN detection heads were more effective than loss engineering.

\section*{Acknowledgements}
This work was supported under the FactoryIA supercomputer (funded by the Ile-de-France Regional Council), and by a State grant managed by the French National Research Agency under France 2030 (grant reference ANR-22-PECY-0011, COMPROMIS project). The authors also thank all research partners and open-source contributors whose tools supported this work.

\bibliography{main}

\clearpage
\appendix

\begin{center}
    \Large \textbf{Enhancing Transferability of Targeted Adversarial Attacks for Object Detection} \\
    \vspace{0.5em}
    \large \textbf{Supplementary Material}
\end{center}

This supplementary material provides additional pseudo-code and extended empirical analyses to support the findings presented in the main paper. It is organized as follows:

\begin{itemize}
    \item \textbf{Appendix~\ref{sec:pseudo_code}:} the complete pseudo-code of the GSOD optimization algorithm.
    \item \textbf{Appendix~\ref{sec:hyperparameter}:} sensitivity analyses of the hyperparameters, including grid granularity ($N \times N$), stochastic view count ($K$), perturbation budget ($\epsilon$) and optimization iterations ($T$), and the computational cost of each method.
    \item \textbf{Appendix~\ref{sec:asr_extended}:} the Attack Success Rate (ASR) across Intersection over Union (IoU) thresholds.
    \item \textbf{Appendix~\ref{sec:extended_budgets}:} evaluations under alternate perturbation budgets ($\epsilon = 16$ and $\epsilon = 8$) against targeted misclassification attacks, and the perceptibility (LPIPS and SSIM) of GSOD perturbations.
    \item \textbf{Appendix~\ref{sec:scale_breakdown}:} a scale-wise performance breakdown ($mAP_s$, $mAP_m$ and $mAP_l$) on MS COCO, comparing specialized object detection attacks and block-based classification transformations.
    \item \textbf{Appendix~\ref{sec:qualitative_visualizations}:} qualitative examples comparing GSOD with the other attacks and transformations.
\end{itemize}

\section{GSOD Algorithm Pseudo-code}
\label{sec:pseudo_code}

We provide here the pseudo-code for the pipeline of GSOD in Algorithm~\ref{alg:gsod}. 

\clearpage
\subsection{Algorithm}
\begin{algorithm}[ht]
\caption{Grid Shuffling for Object Detection (GSOD)}
\label{alg:gsod}
\begin{algorithmic}[1]
\REQUIRE Surrogate model $f_{\text{surr}}$, Benign image $x$, Scene ground-truth labels $Y$, Attacked object index $i$, Target Class $y_{\text{target}}$
\REQUIRE Perturbation budget $\epsilon$, Iterations $T$, Momentum decay $\mu$, Grid size $N$, Stochastic views $K$, Min Scale $s_{\text{min}}$, Step size $\alpha$
\STATE $g_0 = 0$, $x_0 = x$
\STATE Construct pseudo-target set $\hat{Y}$ by changing the class of object $i$ in $Y$ to $y_{\text{target}}$
\FOR{$t = 0$ to $T-1$}
    \STATE $\mathcal{G} = 0$
    \FOR{$k = 1$ to $K$}
        \STATE Sample random permutation $\pi_k$ for $N \times N$ grid
        \STATE $x'_k = \text{GridShuffle}(x_t, \pi_k)$ \COMMENT{Permute image patches}
        \STATE $\hat{Y}'_k = \text{SyncTargets}(\hat{Y}, \pi_k, N)$ \COMMENT{Slice all boxes at boundaries and permute}
        \STATE $x_{k,\text{res}}', \hat{Y}_{k,\text{res}}' = \text{Resize-Pad}(x'_k, \hat{Y}_k', s_{\text{min}})$ \COMMENT{Scale input image and boxes}
        \STATE Calculate loss $J = \mathcal{L}_{\text{det}}(f_{\text{surr}}(x_{k,\text{res}}'), \hat{Y}_{k,\text{res}}')$
        \STATE $\mathcal{G} = \mathcal{G} + \nabla_{x_t} J$
    \ENDFOR
    \STATE $\mathcal{G}_{\text{avg}} = \mathcal{G} / K$ \COMMENT{Average gradient over views}
    \STATE $\bar{g}_{t+1} = \mathcal{G}_{\text{avg}} / \text{mean}(|\mathcal{G}_{\text{avg}}|)$ \COMMENT{Normalize gradient}
    \STATE $g_{t+1} = \mu \cdot g_t + \bar{g}_{t+1}$ \COMMENT{Update momentum}
    \STATE $x_{t+1} = \text{Clip}_{x, \epsilon}(x_t - \alpha \cdot \text{sign}(g_{t+1}))$ \COMMENT{Update adversarial example}
\ENDFOR
\RETURN $x_T$
\end{algorithmic}
\end{algorithm}

\clearpage
\section{Hyperparameter Analysis}
\label{sec:hyperparameter}

\subsection{Sensitivity Analysis on Grid Granularity}
We further investigate the sensitivity of GSOD to its two primary hyperparameters: grid granularity ($N \times N$) and stochastic view count ($K$).

\textbf{Grid Granularity.} Table~\ref{tab:ablation_cuts} reveals that the grid size $N$ exhibits a convex performance trend. Coarse grids ($2\times2$) yield suboptimal transferability (Mean mAP 22.7\%) as the patches remain large enough for surrogates to rely on non-robust global context. Conversely, excessively fine grids ($10\times10$) begin to degrade performance (Mean mAP 17.9\%) by fragmenting object semantics into texture noise. We identify $4\times4$ (Mean mAP 16.7\%) and $6\times6$ (Mean mAP 16.7\%) as the optimal operating range, balancing context disruption with semantic preservation. We note that for datasets featuring drastically different image resolutions or object scales (\eg, aerial or medical datasets), this parameter could be adjusted to find a different optimal configuration.

\begin{table}[ht]
\centering
\caption{Sensitivity analysis of Grid Granularity ($N \times N$) on PASCAL VOC. Results are \textbf{mAP / mAR} (\%). Lower is Better. Attacks were generated using a surrogate ensemble of Faster R-CNN and YOLOv3. The Baseline setting is $4\times4$. }
\label{tab:ablation_cuts}
\resizebox{\textwidth}{!}{%
\begin{tabular}{lcccccc}
\toprule
\textbf{Model} & \textbf{$N=2$} & \textbf{$N=3$} & \textbf{$N=4$ (Base)} & \textbf{$N=6$} & \textbf{$N=8$} & \textbf{$N=10$} \\
\midrule
Faster R-CNN & 4.5 / 20.3 & 3.2 / 18.5 & \textbf{3.0 / 17.5} & 3.1 / 17.9 & 3.8 / 18.0 & 4.1 / \textbf{17.5} \\
YOLOv3 & 2.8 / \textbf{17.7} & \textbf{2.1} / 19.2 & 4.5 / 24.6 & 4.5 / 24.6 & 8.2 / 27.6 & 10.4 / 29.2 \\
\midrule
FCOS & 14.8 / 44.3 & 10.9 / 40.0 & \textbf{8.7} / 34.6 & \textbf{8.7} / 34.6 & 9.7 / 33.6 & 10.0 / \textbf{33.4} \\
Sparse R-CNN & 17.5 / 45.8 & 13.2 / 40.2 & \textbf{10.8} / 34.8 & \textbf{10.8} / 34.8 & 11.3 / \textbf{33.9} & 11.4 / \textbf{33.9} \\
YOLOX & 32.7 / 52.3 & 26.3 / 49.0 & 22.1 / 44.4 & \textbf{22.0} / 44.8 & 22.1 / \textbf{43.9} & 23.6 / 44.4 \\
DETR & 10.6 / 37.6 & 7.6 / 34.0 & \textbf{6.6} / 29.5 & 6.7 / 29.6 & 7.3 / 28.5 & 6.9 / \textbf{27.9} \\
ConvNeXt & 19.9 / 39.4 & 15.7 / 36.5 & \textbf{14.1} / 34.2 & \textbf{14.1 / 34.0} & 15.1 / 34.6 & 15.9 / 35.1 \\
Swin & 23.5 / 43.6 & 19.2 / 40.3 & 14.2 / 36.2 & 14.5 / 35.8 & \textbf{14.0} / 35.3 & 14.5 / \textbf{35.1} \\
ViTDet & 43.4 / 57.0 & 39.6 / 54.9 & 33.0 / 50.6 & 33.2 / \textbf{50.3} & 33.0 / 50.7 & \textbf{32.5} / 50.5 \\
DINO & 57.1 / 76.4 & 54.3 / 75.9 & 49.9 / 74.3 & 49.7 / 73.9 & \textbf{48.8} / 73.7 & 49.5 / \textbf{73.6} \\
\midrule
\textbf{Mean} & 22.7 / 43.4 & 19.2 / 40.8 & \textbf{16.7} / 38.1 & \textbf{16.7 / 38.0} & 17.3 / \textbf{38.0} & 17.9 / 38.1 \\
\bottomrule
\end{tabular}%
}
\end{table}

\textbf{Number of Views.} Analyzing the stochastic view count $K$ in Table~\ref{tab:ablation_views}, we observe that increasing $K$ improves transferability. While $K=15$ provides the best raw performance (Mean mAP 12.9\%), the gain over $K=3$ (Mean mAP 16.7\%) is weighed against a linear increase in computational cost. Consequently, we adopt $K=3$, which keeps the computational overhead low.

\begin{table}[ht]
\centering
\caption{Sensitivity analysis of Number of Views ($K$) on PASCAL VOC. Results are reported as \textbf{mAP / mAR} (\%). Lower is Better. Attacks were generated using a surrogate ensemble of Faster R-CNN and YOLOv3. The Baseline setting is $K=3$.}
\label{tab:ablation_views}
\resizebox{\textwidth}{!}{%
\begin{tabular}{lcccccc}
\toprule
\textbf{Model} & \textbf{$K=2$} & \textbf{$K=3$ (Base)} & \textbf{$K=5$} & \textbf{$K=7$} & \textbf{$K=10$} & \textbf{$K=15$} \\
\midrule
Faster R-CNN & 3.5 / 19.7 & 3.0 / 17.5 & 2.0 / 16.8 & 2.1 / 16.3 & \textbf{1.7} / 15.7 & \textbf{1.7 / 15.4} \\
YOLOv3 & 3.6 / 23.2 & 4.5 / 24.6 & 1.6 / 19.2 & 1.3 / 18.3 & 1.1 / 17.3 & \textbf{1.0 / 16.4} \\
\midrule
FCOS & 12.3 / 40.3 & 8.7 / 34.6 & 7.8 / 35.0 & 7.3 / 34.0 & 6.7 / 33.2 & \textbf{5.9 / 32.0} \\
Sparse R-CNN & 13.5 / 40.0 & 10.8 / 34.8 & 9.6 / 34.9 & 9.1 / 33.9 & 8.3 / 32.9 & \textbf{8.0 / 31.9} \\
YOLOX & 27.9 / 49.9 & 22.1 / 44.4 & 19.2 / 43.5 & 17.3 / 42.1 & 15.5 / 40.4 & \textbf{13.9 / 39.4} \\
DETR & 8.4 / 34.2 & 6.6 / 29.5 & 5.2 / 30.1 & 5.0 / 29.9 & 4.4 / 29.1 & \textbf{4.1 / 28.1} \\
ConvNeXt & 17.4 / 38.2 & 14.1 / 34.2 & 11.2 / 32.5 & 9.7 / 31.2 & 9.1 / 30.2 & \textbf{8.0 / 28.7} \\
Swin & 19.7 / 41.6 & 14.2 / 36.2 & 13.5 / 35.3 & 12.2 / 34.0 & 11.4 / 32.8 & \textbf{10.6 / 31.8} \\
ViTDet & 40.7 / 55.9 & 33.0 / 50.6 & 33.7 / 50.7 & 31.8 / 49.1 & 30.5 / 47.9 & \textbf{29.0 / 46.6} \\
DINO & 54.4 / 76.0 & 49.9 / 74.3 & 49.6 / 74.0 & 48.9 / 73.7 & 48.0 / 73.5 & \textbf{46.7 / 72.7} \\
\midrule
\textbf{Mean} & 20.1 / 41.9 & 16.7 / 38.1 & 15.3 / 37.2 & 14.5 / 36.3 & 13.7 / 35.3 & \textbf{12.9 / 34.3} \\
\bottomrule
\end{tabular}%
}
\end{table}

\textbf{Computational Cost.} To verify the practical viability of our method, we report the average computational time required to generate an adversarial image across different targeted methods. All configurations are benchmarked on a single NVIDIA GTX TITAN X GPU (Pascal architecture) on the PASCAL VOC 2007 test set. As summarized in Table~\ref{tab:compute_cost}, while low-overhead approaches like white-box methods (TOG at 14.2s) or simple loss-centric ensembles (EBAD at 32.5s) exhibit shorter generation times, they transfer the target class less well to black-box networks (Table~\ref{tab:asr_verification}). GSOD with $K=3$ takes 50.0 seconds per image, slower than TOG and EBAD but faster than CAA at 90.9 seconds. Its transferability gains therefore do not come from a larger computational budget.

\begin{table}[ht]
\centering
\caption{Computational complexity comparison measured as average execution time (seconds per image) evaluated on a single NVIDIA GTX TITAN X GPU on PASCAL VOC.}
\label{tab:compute_cost}
\setlength{\tabcolsep}{12pt}
\begin{tabular}{lc}
\toprule
\textbf{Attack Method} & \textbf{Time (s/image)} \\
\midrule
TOG & 14.2 \\
EBAD & 32.5 \\
\textbf{GSOD (Ours, $K=3$)} & \textbf{50.0} \\
CAA & 90.9 \\
\bottomrule
\end{tabular}
\end{table}

\subsection{Sensitivity Analysis on Number of Iterations and Perturbation Budget}

We expand our sensitivity analysis to evaluate the optimization parameters of the attack, specifically focusing on the perturbation budget ($\epsilon$) and the number of iterations ($T$). 

\textbf{Perturbation Budget ($\epsilon$).} Table~\ref{tab:ablation_eps} indicates that increasing $\epsilon$ improves transferability. While a permissive $\epsilon=30$ yields the best raw performance (Mean mAP 12.5\%), to ensure fair comparisons with prior literature in targeted misclassification attacks for object detection \cite{cai2023ensemble, cai2022context}, we adopt the standard $\epsilon=20$ (Mean mAP 16.7\%) as our baseline.

\begin{table}[ht]
\centering
\caption{Sensitivity analysis of Perturbation Budget ($\epsilon$) on PASCAL VOC. Results are reported as \textbf{mAP / mAR} (\%). Lower is Better. Attacks were generated using a surrogate ensemble of Faster R-CNN and YOLOv3. The Baseline setting is $\epsilon=20$.}
\label{tab:ablation_eps}
\resizebox{\textwidth}{!}{%
\begin{tabular}{lcccccc}
\toprule
\textbf{Model} & \textbf{$\epsilon=5$} & \textbf{$\epsilon=10$} & \textbf{$\epsilon=15$} & \textbf{$\epsilon=20$ (Base)} & \textbf{$\epsilon=25$} & \textbf{$\epsilon=30$} \\
\midrule
Faster R-CNN & 15.0 / 38.0 & 6.2 / 25.5 & 3.8 / 20.6 & 3.0 / 17.5 & 2.3 / 16.7 & \textbf{2.0} / \textbf{16.1} \\
YOLOv3 & 24.3 / 45.3 & 9.2 / 32.2 & 4.3 / 25.4 & 4.5 / 24.6 & 1.6 / 18.7 & \textbf{1.2} / \textbf{16.9} \\
\midrule
FCOS & 39.7 / 63.1 & 21.7 / 50.9 & 14.0 / 42.7 & 8.7 / 34.6 & 7.6 / 33.8 & \textbf{6.0} / \textbf{30.9} \\
Sparse R-CNN & 39.7 / 63.7 & 23.7 / 51.0 & 16.3 / 42.9 & 10.8 / 34.8 & 8.9 / 33.6 & \textbf{7.1} / \textbf{30.1} \\
YOLOX & 53.2 / 67.7 & 37.8 / 57.9 & 28.7 / 51.4 & 22.1 / 44.4 & 19.2 / 43.1 & \textbf{16.3} / \textbf{39.6} \\
DETR & 30.5 / 56.4 & 14.8 / 42.4 & 9.3 / 36.1 & 6.6 / 29.5 & 5.3 / 29.7 & \textbf{4.1} / \textbf{27.8} \\
ConvNeXt & 44.6 / 59.9 & 28.2 / 47.9 & 19.4 / 40.1 & 14.1 / 34.2 & 10.9 / 31.4 & \textbf{8.8} / \textbf{28.9} \\
Swin & 46.3 / 61.7 & 30.7 / 50.5 & 21.4 / 42.5 & 14.2 / 36.2 & 13.2 / 34.7 & \textbf{11.3} / \textbf{32.3} \\
ViTDet & 61.3 / 71.8 & 52.2 / 65.0 & 43.9 / 58.9 & 33.0 / 50.6 & 31.3 / 48.3 & \textbf{26.7} / \textbf{44.3} \\
DINO & 67.0 / 81.7 & 62.2 / 79.4 & 57.2 / 77.5 & 49.9 / 74.3 & 46.6 / 72.8 & \textbf{41.3} / \textbf{69.9} \\
\midrule
\textbf{Mean} & 42.2 / 60.9 & 28.7 / 50.3 & 21.8 / 43.8 & 16.7 / 38.1 & 14.7 / 36.3 & \textbf{12.5} / \textbf{33.7} \\
\bottomrule
\end{tabular}%
}
\end{table}

\textbf{Number of Iterations ($T$).} Analyzing the optimization steps in Table~\ref{tab:ablation_iters}, we observe a monotonic improvement in transferability as $T$ increases. Although an exhaustive $T=200$ achieves the lowest Mean mAP (12.6\%), the gain over $T=50$ (Mean mAP 16.7\%) is weighed against a linear increase in computational cost due to GSOD's multiple stochastic views. Therefore, we adopt $T=50$ as our efficient baseline, securing robust transferability without excessive generation time.

\begin{table}[ht]
\centering
\caption{Sensitivity analysis of the Number of Iterations ($T$) on PASCAL VOC. Results are reported as \textbf{mAP / mAR} (\%). Lower is Better. Attacks were generated using a surrogate ensemble of Faster R-CNN and YOLOv3. The Baseline setting is $T=50$.}
\label{tab:ablation_iters}
\resizebox{\textwidth}{!}{%
\begin{tabular}{lccccccc}
\toprule
\textbf{Model} & \textbf{$T=10$} & \textbf{$T=20$} & \textbf{$T=30$} & \textbf{$T=50$ (Base)} & \textbf{$T=100$} & \textbf{$T=150$} & \textbf{$T=200$} \\
\midrule
Faster R-CNN & 10.0 / 28.3 & 5.8 / 23.1 & 4.0 / 20.6 & 3.0 / 17.5 & 1.9 / 15.9 & 1.7 / 15.1 & \textbf{1.5} / \textbf{14.8} \\
YOLOv3 & 13.8 / 34.2 & 6.9 / 27.3 & 4.3 / 24.2 & 4.5 / 24.6 & 1.3 / 18.2 & 1.0 / 16.7 & \textbf{0.9} / \textbf{16.0} \\
\midrule
FCOS & 23.8 / 50.2 & 16.5 / 44.4 & 13.0 / 40.8 & 8.7 / 34.6 & 7.0 / 34.0 & 5.8 / 32.5 & \textbf{5.4} / \textbf{32.1} \\
Sparse R-CNN & 24.3 / 50.1 & 17.9 / 44.2 & 14.7 / 41.2 & 10.8 / 34.8 & 8.7 / 33.7 & 7.9 / 32.0 & \textbf{7.2} / \textbf{31.1} \\
YOLOX & 41.7 / 58.8 & 33.6 / 53.4 & 28.8 / 50.3 & 22.1 / 44.4 & 17.7 / 42.8 & 15.4 / 41.1 & \textbf{14.2} / \textbf{39.7} \\
DETR & 18.0 / 43.0 & 11.8 / 37.5 & 9.4 / 35.1 & 6.6 / 29.5 & 4.6 / 29.7 & 3.9 / 28.3 & \textbf{3.8} / \textbf{27.6} \\
ConvNeXt & 30.4 / 48.1 & 22.3 / 42.2 & 18.3 / 38.9 & 14.1 / 34.2 & 10.2 / 31.6 & 8.7 / 29.4 & \textbf{7.7} / \textbf{28.4} \\
Swin & 31.4 / 50.1 & 24.1 / 44.4 & 20.4 / 41.4 & 14.2 / 36.2 & 12.3 / 34.4 & 10.9 / 32.6 & \textbf{10.2} / \textbf{32.0} \\
ViTDet & 48.6 / 62.0 & 43.6 / 58.2 & 41.2 / 56.0 & 33.0 / 50.6 & 32.7 / 49.9 & 30.1 / 47.8 & \textbf{28.9} / \textbf{46.8} \\
DINO & 60.1 / 78.0 & 57.0 / 76.8 & 55.0 / 76.1 & 49.9 / 74.3 & 48.6 / 73.9 & 47.3 / 73.0 & \textbf{46.2} / \textbf{72.9} \\
\midrule
\textbf{Mean} & 30.2 / 50.3 & 24.0 / 45.1 & 20.9 / 42.5 & 16.7 / 38.1 & 14.5 / 36.4 & 13.3 / 34.9 & \textbf{12.6} / \textbf{34.1} \\
\bottomrule
\end{tabular}%
}
\end{table}

\clearpage

\section{Extended Attack Success Rate (ASR) Analysis}
\label{sec:asr_extended}

As outlined in the main paper, evaluating targeted attacks via Attack Success Rate (ASR) is highly dependent on the chosen geometric constraints. Table~\ref{tab:asr_sensitivity} reports the ASR across lenient (0.1), moderate (0.3), and strict (0.5) Intersection over Union (IoU) criteria on PASCAL VOC. We observe a consistent drop in success rates as the threshold becomes stricter (\eg, dropping from 81.9\% at IoU 0.1 to 65.5\% at IoU 0.5 on DETR). This occurs because GSOD's optimization can fragment the original bounding box into multiple localized predictions of the target class. A strict IoU threshold does not count these fragments as successes, even when the source class is no longer detected. mAP and mAR integrate over several IoU thresholds and are less sensitive to this fragmentation, but, as discussed in Sec.~\ref{sec:setup}, they do not show on their own that the target class is predicted. We therefore verify target injection with ASR@0.3, following CAA and EBAD.

\begin{table}[t]
\centering
\caption{Targeted Attack Success Rate (ASR in \%) of GSOD at varying IoU thresholds on PASCAL VOC. Higher is Better. Attacks were generated using a surrogate ensemble of Faster R-CNN and YOLOv3.}
\label{tab:asr_sensitivity}
{\footnotesize
\setlength{\tabcolsep}{8pt}
\begin{tabular}{l|ccc}
\toprule
\multicolumn{4}{c}{\textbf{GSOD (Ours)}} \\
\midrule
\textbf{Victim Model} & \textbf{ASR@0.1} & \textbf{ASR@0.3} & \textbf{ASR@0.5} \\
\midrule
Faster R-CNN & 97.4 & 87.6 & 68.1 \\
YOLOv3 & 89.8 & 77.1 & 58.3 \\
\midrule
ConvNeXt & 80.1 & 70.6 & 57.7 \\
DETR & 81.9 & 76.1 & 65.5 \\
DINO & 59.0 & 47.1 & 40.4 \\
FCOS & 85.8 & 79.4 & 70.1 \\
Sparse R-CNN & 81.6 & 73.0 & 62.2 \\
Swin & 78.8 & 70.6 & 59.4 \\
ViTDet & 39.3 & 29.5 & 22.8 \\
YOLOX & 71.3 & 54.4 & 37.8 \\
\bottomrule
\end{tabular}
}
\end{table}

\clearpage
\section{Extended Evaluation under Different Perturbation Budgets}
\label{sec:extended_budgets}

To further evaluate the robustness and transferability of GSOD, we conduct additional evaluations on the MS COCO dataset across $\epsilon = 16$ and $\epsilon = 8$ perturbation budgets. Tables~\ref{tab:coco_missclassification_eps16} and \ref{tab:coco_missclassification_eps8} present the performance comparison with state-of-the-art targeted misclassification attacks (TOG, CAA, EBAD). At both budgets, GSOD achieves the lowest mAP and mAR on all eight black-box victims, while CAA and EBAD remain stronger on the white-box surrogates at $\epsilon=8$.

\begin{table}[ht]
\centering
\caption{Comparison with Targeted Misclassification Attacks on MS COCO ($\epsilon = 16$). Results reported as \textbf{mAP / mAR} (\%). Lower is better. Attacks were generated using a surrogate ensemble of Faster R-CNN and YOLOv3.}
\label{tab:coco_missclassification_eps16}
\resizebox{\textwidth}{!}{%
\setlength{\tabcolsep}{4pt}
\begin{tabular}{l|c|ccc|c}
\toprule
\textbf{Model} & \textbf{Benign} & \textbf{TOG} & \textbf{CAA} & \textbf{EBAD} & \textbf{GSOD (Ours)} \\
\midrule
Faster R-CNN & 37.4 / 51.7 & 14.2 / 22.7 & 8.1 / \textbf{17.9} & 13.0 / 20.0 & \textbf{6.5} / 18.9 \\
YOLOv3       & 30.8 / 43.0 & 14.2 / 23.7 & 8.2 / \textbf{18.1} & 11.9 / 19.7 & \textbf{7.4} / 20.5 \\
\midrule
FCOS         & 42.3 / 60.1 & 30.1 / 46.3 & 30.3 / 48.6 & 30.9 / 48.1 & \textbf{16.2 / 35.9} \\
Sparse R-CNN  & 44.2 / 61.7 & 30.4 / 46.3 & 30.8 / 48.6 & 31.0 / 48.0 & \textbf{17.3 / 34.9} \\
YOLOX        & 49.1 / 62.4 & 40.1 / 52.2 & 39.9 / 52.8 & 40.6 / 53.2 & \textbf{28.4 / 44.5} \\
DETR         & 39.9 / 56.1 & 24.0 / 38.0 & 23.6 / 39.1 & 23.4 / 37.5 & \textbf{11.5 / 27.6} \\
ConvNeXt     & 46.2 / 59.0 & 34.9 / 45.0 & 35.2 / 46.7 & 36.0 / 47.2 & \textbf{21.1 / 35.4} \\
Swin         & 46.0 / 59.2 & 35.3 / 46.2 & 34.8 / 47.2 & 35.8 / 47.4 & \textbf{22.6 / 37.0} \\
ViTDet       & 51.5 / 63.2 & 42.2 / 52.4 & 42.4 / 53.5 & 43.2 / 54.1 & \textbf{34.9 / 46.6} \\
DINO         & 57.3 / 77.0 & 49.3 / 69.8 & 49.7 / 70.5 & 50.1 / 70.8 & \textbf{43.7 / 66.4} \\
\midrule
\textbf{Mean} & 44.5 / 59.3 & 31.5 / 44.3 & 30.3 / 44.3 & 31.6 / 44.6 & \textbf{21.0 / 36.8} \\
\bottomrule
\end{tabular}%
}
\end{table}

\begin{table}[ht]
\centering
\caption{Comparison with Targeted Misclassification Attacks on MS COCO ($\epsilon = 8$). Results reported as \textbf{mAP / mAR} (\%). Lower is better. Attacks were generated using a surrogate ensemble of Faster R-CNN and YOLOv3.}
\label{tab:coco_missclassification_eps8}
\resizebox{\textwidth}{!}{%
\setlength{\tabcolsep}{4pt}
\begin{tabular}{l|c|ccc|c}
\toprule
\textbf{Model} & \textbf{Benign} & \textbf{TOG} & \textbf{CAA} & \textbf{EBAD} & \textbf{GSOD (Ours)} \\
\midrule
Faster R-CNN & 37.4 / 51.7 & 16.3 / 25.1 & \textbf{10.3} / 22.7 & 13.9 / \textbf{20.8} & 11.5 / 25.8 \\
YOLOv3       & 30.8 / 43.0 & 15.3 / 25.0 & \textbf{9.7 / 20.4} & 13.2 / 21.2 & 14.6 / 28.1 \\
\midrule
FCOS         & 42.3 / 60.1 & 34.3 / 51.1 & 35.6 / 53.5 & 34.9 / 52.4 & \textbf{25.4 / 45.6} \\
Sparse R-CNN  & 44.2 / 61.7 & 34.8 / 51.5 & 36.5 / 54.2 & 35.4 / 52.8 & \textbf{26.6 / 45.3} \\
YOLOX        & 49.1 / 62.4 & 43.5 / 55.9 & 44.2 / 57.5 & 44.1 / 56.8 & \textbf{37.1 / 52.0} \\
DETR         & 39.9 / 56.1 & 27.8 / 42.2 & 29.0 / 45.6 & 27.0 / 42.2 & \textbf{19.1 / 35.9} \\
ConvNeXt     & 46.2 / 59.0 & 39.2 / 50.5 & 40.0 / 52.3 & 40.1 / 51.8 & \textbf{31.1 / 44.9} \\
Swin         & 46.0 / 59.2 & 39.3 / 51.0 & 40.1 / 52.8 & 40.3 / 52.3 & \textbf{32.0 / 46.2} \\
ViTDet       & 51.5 / 63.2 & 46.6 / 57.5 & 47.3 / 58.6 & 47.5 / 58.5 & \textbf{43.1 / 54.7} \\
DINO         & 57.3 / 77.0 & 53.1 / 73.7 & 53.6 / 74.0 & 53.8 / 74.3 & \textbf{50.5 / 72.1} \\
\midrule
\textbf{Mean} & 44.5 / 59.3 & 35.0 / 48.4 & 34.6 / 49.2 & 35.0 / 48.3 & \textbf{29.1 / 45.1} \\
\bottomrule
\end{tabular}%
}
\end{table}

\textbf{Perceptibility.} Table~\ref{tab:perceptibility} reports perceptual distances (LPIPS~\cite{zhang2018unreasonable} and SSIM~\cite{wang2004image}) between benign and adversarial images for GSOD on MS COCO. At $\epsilon=20$, the mean LPIPS is 0.43 and the mean SSIM is 0.54; at $\epsilon=16$, they are 0.36 and 0.61. The perturbations therefore remain visible at these budgets, which we use for comparability with prior work.

\begin{table}[ht]
\centering
\caption{Perceptual distance between benign and GSOD adversarial images on MS COCO (mean $\pm$ std). Lower LPIPS and higher SSIM indicate less visible perturbations.}
\label{tab:perceptibility}
{\footnotesize
\setlength{\tabcolsep}{8pt}
\begin{tabular}{l|cc}
\toprule
\textbf{Budget} & \textbf{LPIPS} $\downarrow$ & \textbf{SSIM} $\uparrow$ \\
\midrule
$\epsilon=16$ & 0.36 $\pm$ 0.14 & 0.61 $\pm$ 0.14 \\
$\epsilon=20$ & 0.43 $\pm$ 0.16 & 0.54 $\pm$ 0.16 \\
\bottomrule
\end{tabular}
}
\end{table}

\clearpage
\section{Detailed Scale-Wise Performance Breakdown}
\label{sec:scale_breakdown}

To examine how the attacks behave across object scales, we report the detailed scale-wise performance breakdown ($mAP_s$, $mAP_m$, and $mAP_l$) on the MS COCO dataset. Table~\ref{tab:coco_scale_breakdown_attacks} evaluates GSOD against specialized object detection attacks (TOG, CAA, EBAD), while Table~\ref{tab:coco_transforms_scale_breakdown_baselines} isolates the contribution of our grid mechanism by benchmarking it directly against grid-based classification transformations (SIA, BSR).

Evaluating adversarial transferability across scale dimensions reveals that large objects ($mAP_l$) are inherently harder to attack because their expansive pixel footprints provide victim models with  strong structural priors and deep contextual reinforcement. Consequently, prior specialized detection attacks like CAA and EBAD experience steep transfer failures when shifting to unseen black-box detectors, only reducing the mean $mAP_l$ from 69.5\% to 47.0\% and 48.9\%, respectively. While existing block-based input augmentations (\eg, SIA, BSR) add structural data diversity, their reliance on random, rectilinear cuts introduces a limitation: these random boundaries restrict shuffling to localized blocks and leave significant residual horizontal or vertical context intact. In contrast, GSOD's uniform grid allows unconstrained global patch permutations. GSOD drives the global mean $mAP_l$ down to \textbf{21.8\%}, outperforming both BSR (29.2\%) and CAA (47.0\%). The advantage is not limited to large objects: GSOD also obtains the lowest mean mAP on small and medium objects. It suppresses global mean $mAP_s$ to \textbf{9.5\%}, outperforming the 12.3\% achieved by both BSR and CAA, and the 13.5\% of EBAD.

\begin{sidewaystable}
\centering
\caption{Detailed scale-wise performance breakdown ($mAP_s$ / $mAP_m$ / $mAP_l$, \%) on MS COCO. Lower is better. Attacks are generated using a surrogate ensemble of Faster R-CNN and YOLOv3.}
\label{tab:coco_scale_breakdown_attacks}
\resizebox{\textwidth}{!}{%
\setlength{\tabcolsep}{2.5pt}
\begin{tabular}{l|ccc|ccc|ccc|ccc|ccc}
\toprule
\multirow{2}{*}{\textbf{Victim Model}} & \multicolumn{3}{c|}{\textbf{Benign}} & \multicolumn{3}{c|}{\textbf{TOG}} & \multicolumn{3}{c|}{\textbf{CAA}} & \multicolumn{3}{c|}{\textbf{EBAD}} & \multicolumn{3}{c}{\textbf{GSOD (Ours)}} \\
 & $mAP_s$ & $mAP_m$ & $mAP_l$ & $mAP_s$ & $mAP_m$ & $mAP_l$ & $mAP_s$ & $mAP_m$ & $mAP_l$ & $mAP_s$ & $mAP_m$ & $mAP_l$ & $mAP_s$ & $mAP_m$ & $mAP_l$ \\
\midrule
Faster R-CNN & 20.5 & 43.1 & 57.9 & 9.2 & 17.0 & 17.2 & \textbf{3.6} & \textbf{3.3} & 5.9 & 8.9 & 15.7 & 14.7 & 6.1 & 4.6 & \textbf{3.3} \\
YOLOv3       & 16.0 & 36.0 & 57.5 & 6.4 & 14.0 & 15.8 & \textbf{5.1} & 4.3 & \textbf{5.7} & 6.3 & 13.3 & 13.7 & 5.7 & \textbf{3.2} & 8.3 \\
\midrule
FCOS         & 21.0 & 46.3 & 67.6 & 13.6 & 30.6 & 52.0 & 12.0 & 27.6 & 48.7 & 13.2 & 31.3 & 51.2 & \textbf{8.6} & \textbf{8.2} & \textbf{13.1} \\
Sparse R-CNN  & 21.6 & 47.6 & 69.5 & 12.5 & 31.0 & 50.4 & 11.3 & 28.2 & 48.2 & 12.7 & 30.8 & 49.1 & \textbf{8.9} & \textbf{11.1} & \textbf{14.1} \\
YOLOX        & 26.6 & 54.5 & 75.6 & 17.6 & 42.1 & 66.1 & 17.2 & 41.5 & 64.7 & 17.5 & 42.7 & 66.4 & \textbf{10.6} & \textbf{17.2} & \textbf{29.2} \\
DETR         & 18.1 & 44.3 & 70.4 & 9.8 & 25.1 & 37.1 & 8.0 & 18.7 & 40.5 & 9.4 & 24.1 & 32.7 & \textbf{6.0} & \textbf{8.1} & \textbf{8.0} \\
ConvNeXt     & 24.8 & 49.2 & 69.1 & 14.2 & 34.9 & 57.2 & 13.5 & 33.0 & 56.2 & 14.4 & 34.7 & 57.2 & \textbf{8.9} & \textbf{12.4} & \textbf{18.3} \\
Swin         & 25.2 & 49.2 & 69.3 & 15.4 & 34.8 & 58.2 & 14.3 & 32.3 & 55.3 & 15.5 & 35.2 & 58.0 & \textbf{9.7} & \textbf{12.5} & \textbf{18.9} \\
ViTDet       & 27.0 & 54.7 & 76.0 & 18.6 & 42.5 & 68.2 & 18.0 & 42.8 & 67.0 & 17.8 & 43.2 & 68.5 & \textbf{13.7} & \textbf{26.1} & \textbf{40.8} \\
DINO         & 26.7 & 57.7 & 82.0 & 20.4 & 48.7 & 77.8 & 19.9 & 49.9 & 77.4 & 19.8 & 48.7 & 77.8 & \textbf{16.5} & \textbf{33.5} & \textbf{64.6} \\
\midrule
\textbf{Mean} & 22.7 & 48.2 & 69.5 & 13.8 & 32.1 & 50.0 & 12.3 & 28.2 & 47.0 & 13.5 & 32.0 & 48.9 & \textbf{9.5} & \textbf{13.7} & \textbf{21.8} \\
\bottomrule
\end{tabular}%
}
\end{sidewaystable}

\begin{table}[ht]
\centering
\caption{Detailed scale-wise performance breakdown ($mAP_s$ / $mAP_m$ / $mAP_l$, \%) of input transformations on MS COCO. Lower is better. Attacks are generated using a surrogate ensemble of Faster R-CNN and YOLOv3.}
\label{tab:coco_transforms_scale_breakdown_baselines}
\resizebox{\textwidth}{!}{%
\setlength{\tabcolsep}{3.5pt}
\begin{tabular}{l|ccc|ccc|ccc}
\toprule
\multirow{2}{*}{\textbf{Victim Model}} & \multicolumn{3}{c|}{\textbf{SIA}} & \multicolumn{3}{c|}{\textbf{BSR}} & \multicolumn{3}{c}{\textbf{GSOD (Ours)}} \\
 & $mAP_s$ & $mAP_m$ & $mAP_l$ & $mAP_s$ & $mAP_m$ & $mAP_l$ & $mAP_s$ & $mAP_m$ & $mAP_l$ \\
\midrule
Faster R-CNN  & 8.5  & 16.4 & 12.3          & 9.7           & 16.3 & 12.7 & \textbf{6.1}  & \textbf{4.6}  & \textbf{3.3}  \\
YOLOv3        & 6.4  & 12.5 & \textbf{7.2}  & 9.0           & 17.0 & 15.3 & \textbf{5.7}  & \textbf{3.2}  & 8.3           \\
\midrule
FCOS          & 11.5 & 22.2 & 25.9          & 11.8          & 20.6 & 20.7 & \textbf{8.6}  & \textbf{8.2}  & \textbf{13.1} \\
Sparse R-CNN   & 12.0 & 24.7 & 27.4          & 12.0          & 22.1 & 22.6 & \textbf{8.9}  & \textbf{11.1} & \textbf{14.1} \\
YOLOX         & 15.4 & 35.6 & 48.9          & 13.6          & 30.8 & 37.0 & \textbf{10.6} & \textbf{17.2} & \textbf{29.2} \\
DETR          & 8.8  & 20.8 & 20.7          & 9.7           & 19.4 & 18.5 & \textbf{6.0}  & \textbf{8.1}  & \textbf{8.0}  \\
ConvNeXt      & 12.0 & 26.6 & 34.2          & 12.7          & 23.0 & 25.9 & \textbf{8.9}  & \textbf{12.4} & \textbf{18.3} \\
Swin          & 12.6 & 27.1 & 35.7          & 12.3          & 23.9 & 26.9 & \textbf{9.7}  & \textbf{12.5} & \textbf{18.9} \\
ViTDet        & 16.3 & 38.3 & 56.4          & 15.9          & 34.3 & 46.3 & \textbf{13.7} & \textbf{26.1} & \textbf{40.8} \\
DINO          & 18.4 & 43.6 & 73.6          & \textbf{16.1} & 38.6 & 66.7 & 16.5          & \textbf{33.5} & \textbf{64.6} \\
\midrule
\textbf{Mean} & 12.2 & 26.8 & 34.2          & 12.3          & 24.6 & 29.2 & \textbf{9.5}  & \textbf{13.7} & \textbf{21.8} \\
\bottomrule
\end{tabular}%
}
\end{table}

\clearpage
\section{Qualitative Visualizations of Adversarial Perturbations}
\label{sec:qualitative_visualizations}

\begin{figure}[p]
    \centering
    \includegraphics[width=\linewidth]{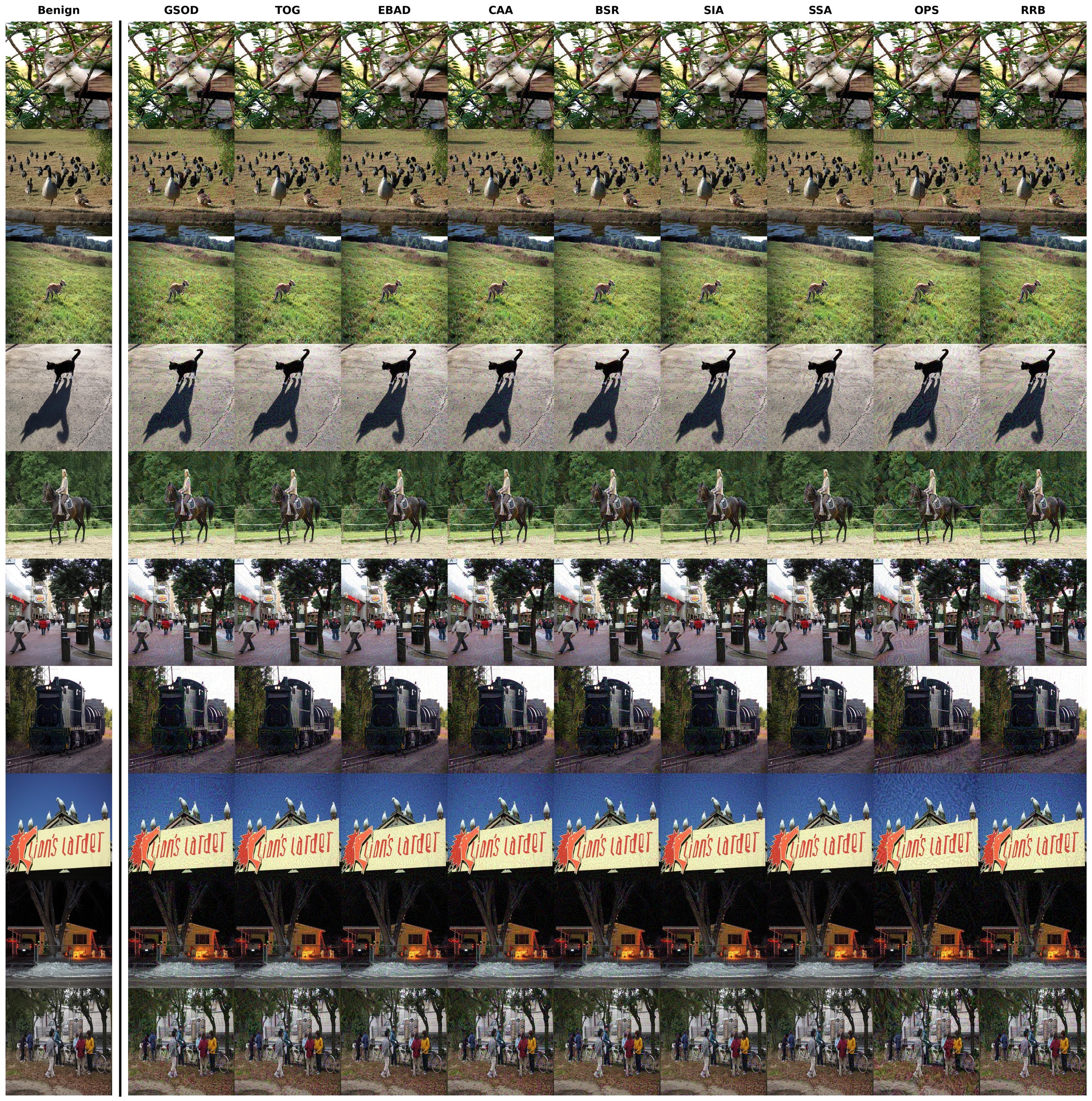}
    \caption{Qualitative comparison of benign images and their corresponding adversarial examples generated under an $\epsilon = 20$ budget. The grid illustrates ten sample rows from the PASCAL VOC 2007 dataset. The original images (left) are separated by a vertical line from the outputs of adversarial attacks (right).}
    \label{fig:adversarial_comparison_grid}
\end{figure}

To demonstrate the visual quality of the generated adversarial examples, we provide a comprehensive grid visualization of the perturbed images. Figure~\ref{fig:adversarial_comparison_grid} displays ten randomly selected samples from the PASCAL VOC 2007 test set under a perturbation budget of $\epsilon = 20$. The layout displays the original, benign scenes on the left, separated by a vertical divider line from the corresponding adversarial examples generated by specialized targeted object detection attacks (GSOD, TOG, EBAD, CAA) and baseline input transformations (BSR, SIA, SSA, OPS, RRB).

\end{document}